\documentclass[10pt,twocolumn,letterpaper]{article}

\PassOptionsToPackage{hyphens}{url}
\IfFileExists{latexml.sty}{\usepackage{latexml}}{\newif\iflatexml}
\usepackage{preprint}
\newcommand{\abstractcolumnbreak}{\vadjust{\penalty-10000}}
\makeatletter
  \AtBeginDocument{\raggedbottom\AddToHookNext{shipout/after}{%
    \global\let\@textbottom\relax\global\let\@texttop\relax}}
\makeatother

\newlength{\qualgap}
\newlength{\qualpanelwidth}
\newlength{\qualleft}
\newlength{\qualtracksep}
\newlength{\qualnamesep}
\newlength{\qualpresetsep}
\definecolor{qualeffort1}{HTML}{EBC9B7}
\definecolor{qualeffort2}{HTML}{EBA58F}
\definecolor{qualeffort3}{HTML}{EB6834}
\definecolor{qualeffort4}{HTML}{C0582E}
\definecolor{qualeffort5}{HTML}{8F3421}
\colorlet{qualeffort6}{qualeffort5!75!black}
\definecolor{qualeffortink}{HTML}{292A27}
\DeclareRobustCommand{\qualefforttext}{%
\mbox{%
\textcolor{qualeffort1}{r}%
\textcolor{qualeffort1!71!qualeffort2}{e}%
\textcolor{qualeffort1!43!qualeffort2}{a}%
\textcolor{qualeffort1!14!qualeffort2}{s}%
\textcolor{qualeffort2!86!qualeffort3}{o}%
\textcolor{qualeffort2!57!qualeffort3}{n}%
\textcolor{qualeffort2!29!qualeffort3}{i}%
\textcolor{qualeffort3}{n}%
\textcolor{qualeffort3!71!qualeffort4}{g}\space
\textcolor{qualeffort3!43!qualeffort4}{e}%
\textcolor{qualeffort4}{ff}%
\textcolor{qualeffort4!57!qualeffort5}{o}%
\textcolor{qualeffort4!29!qualeffort5}{r}%
\textcolor{qualeffort5}{t}%
}%
}
\newcommand{\qualtrim}[3]{\expandafter\def\csname qualtrim@#1\endcsname{0bp #2bp 0bp #3bp}}
\qualtrim{u01/baseline/02-dvlt_r16.pdf}{20.0}{4.0}
\qualtrim{u01/baseline/03-vggt_omega.pdf}{58.5}{0.0}
\qualtrim{u01/baseline/04-da3_giant.pdf}{83.0}{0.0}
\qualtrim{u01/baseline/05-pi3.pdf}{83.5}{6.5}
\qualtrim{u01/baseline/06-mapanything_me.pdf}{28.5}{0.0}
\qualtrim{u01/effort/01-loopvim_low_C16_R16.pdf}{20.0}{0.0}
\qualtrim{u01/effort/02-loopvim_med_C32_R16.pdf}{20.0}{0.0}
\qualtrim{u01/effort/03-loopvim_high_C64_R16.pdf}{20.0}{0.0}
\qualtrim{u01/effort/04-loopvim_xhigh_C64_R24.pdf}{20.0}{0.0}
\qualtrim{u01/effort/05-loopvim_max_C128_R24.pdf}{20.0}{0.0}
\qualtrim{u02/baseline/02-dvlt_r16.pdf}{0.0}{0.0}
\qualtrim{u02/baseline/03-vggt_omega.pdf}{0.0}{0.0}
\qualtrim{u02/baseline/04-da3_giant.pdf}{0.0}{13.486}
\qualtrim{u02/baseline/05-pi3.pdf}{0.0}{0.0}
\qualtrim{u02/baseline/06-mapanything_me.pdf}{0.0}{0.0}
\qualtrim{u02/effort/01-loopvim_low_C16_R16.pdf}{0.0}{0.0}
\qualtrim{u02/effort/02-loopvim_med_C32_R16.pdf}{0.0}{0.0}
\qualtrim{u02/effort/03-loopvim_high_C64_R16.pdf}{0.0}{0.0}
\qualtrim{u02/effort/04-loopvim_xhigh_C64_R24.pdf}{0.0}{0.0}
\qualtrim{u02/effort/05-loopvim_max_C128_R24.pdf}{0.0}{0.0}
\qualtrim{u03/baseline/02-dvlt_r16.pdf}{52.408}{3.488}
\qualtrim{u03/baseline/03-vggt_omega.pdf}{0.0}{0.0}
\qualtrim{u03/baseline/04-da3_giant.pdf}{0.0}{0.0}
\qualtrim{u03/baseline/05-pi3.pdf}{41.925}{0.0}
\qualtrim{u03/baseline/06-mapanything_me.pdf}{0.0}{0.0}
\qualtrim{u03/effort/01-loopvim_low_C16_R16.pdf}{0.0}{0.0}
\qualtrim{u03/effort/02-loopvim_med_C32_R16.pdf}{0.0}{0.0}
\qualtrim{u03/effort/03-loopvim_high_C64_R16.pdf}{0.0}{0.0}
\qualtrim{u03/effort/04-loopvim_xhigh_C64_R24.pdf}{0.0}{0.0}
\qualtrim{u03/effort/05-loopvim_max_C128_R24.pdf}{0.0}{0.0}
\qualtrim{u04/baseline/02-dvlt_r16.pdf}{10.495}{0.0}
\qualtrim{u04/baseline/03-vggt_omega.pdf}{0.0}{0.0}
\qualtrim{u04/baseline/04-da3_giant.pdf}{0.0}{0.0}
\qualtrim{u04/baseline/05-pi3.pdf}{0.0}{0.0}
\qualtrim{u04/baseline/06-mapanything_me.pdf}{33.488}{0.0}
\qualtrim{u04/effort/01-loopvim_low_C16_R16.pdf}{0.0}{0.0}
\qualtrim{u04/effort/02-loopvim_med_C32_R16.pdf}{0.0}{0.0}
\qualtrim{u04/effort/03-loopvim_high_C64_R16.pdf}{0.0}{0.0}
\qualtrim{u04/effort/04-loopvim_xhigh_C64_R24.pdf}{0.0}{0.0}
\qualtrim{u04/effort/05-loopvim_max_C128_R24.pdf}{0.0}{0.0}
\qualtrim{u04/effort/06-loopvim_ultra_C128_R32.pdf}{0.0}{0.0}
\qualtrim{u07/baseline/02-dvlt_r16.pdf}{27.453}{0.0}
\qualtrim{u07/baseline/03-vggt_omega.pdf}{10.978}{0.0}
\qualtrim{u07/baseline/04-da3_giant.pdf}{28.451}{0.0}
\qualtrim{u07/baseline/05-pi3.pdf}{17.468}{1.492}
\qualtrim{u07/baseline/06-mapanything_me.pdf}{47.922}{0.0}
\qualtrim{u07/effort/01-loopvim_low_C16_R16.pdf}{0.0}{0.0}
\qualtrim{u07/effort/02-loopvim_med_C32_R16.pdf}{0.0}{0.0}
\qualtrim{u07/effort/03-loopvim_high_C64_R16.pdf}{0.0}{0.0}
\qualtrim{u07/effort/04-loopvim_xhigh_C64_R24.pdf}{0.0}{0.0}
\qualtrim{u07/effort/05-loopvim_max_C128_R24.pdf}{0.0}{0.0}
\qualtrim{u07/effort/06-loopvim_ultra_C128_R32.pdf}{0.0}{0.0}
\qualtrim{u08/baseline/02-dvlt_r16.pdf}{0.0}{0.0}
\qualtrim{u08/baseline/03-vggt_omega.pdf}{0.0}{3.991}
\qualtrim{u08/baseline/04-da3_giant.pdf}{0.0}{0.0}
\qualtrim{u08/baseline/05-pi3.pdf}{0.0}{0.0}
\qualtrim{u08/baseline/06-mapanything_me.pdf}{1.994}{0.0}
\qualtrim{u08/effort/01-loopvim_low_C16_R16.pdf}{0.0}{0.0}
\qualtrim{u08/effort/02-loopvim_med_C32_R16.pdf}{0.0}{0.0}
\qualtrim{u08/effort/03-loopvim_high_C64_R16.pdf}{0.0}{0.0}
\qualtrim{u08/effort/04-loopvim_xhigh_C64_R24.pdf}{0.0}{0.0}
\qualtrim{u08/effort/05-loopvim_max_C128_R24.pdf}{0.0}{0.0}
\qualtrim{u08/effort/06-loopvim_ultra_C128_R32.pdf}{0.0}{0.0}
\qualtrim{u09/baseline/02-dvlt_r16.pdf}{0.0}{0.0}
\qualtrim{u09/baseline/03-vggt_omega.pdf}{0.0}{0.0}
\qualtrim{u09/baseline/04-da3_giant.pdf}{0.0}{0.0}
\qualtrim{u09/baseline/05-pi3.pdf}{25.99}{0.0}
\qualtrim{u09/baseline/06-mapanything_me.pdf}{7.496}{44.984}
\qualtrim{u09/effort/01-loopvim_low_C16_R16.pdf}{0.0}{0.0}
\qualtrim{u09/effort/02-loopvim_med_C32_R16.pdf}{0.0}{0.0}
\qualtrim{u09/effort/03-loopvim_high_C64_R16.pdf}{0.0}{0.0}
\qualtrim{u09/effort/04-loopvim_xhigh_C64_R24.pdf}{0.0}{0.0}
\qualtrim{u09/effort/05-loopvim_max_C128_R24.pdf}{0.0}{0.0}
\qualtrim{u09/effort/06-loopvim_ultra_C128_R32.pdf}{0.0}{0.0}
\qualtrim{u10/baseline/02-dvlt_r16.pdf}{0.0}{0.0}
\qualtrim{u10/baseline/03-vggt_omega.pdf}{1.498}{0.0}
\qualtrim{u10/baseline/04-da3_giant.pdf}{3.997}{83.464}
\qualtrim{u10/baseline/05-pi3.pdf}{0.0}{0.0}
\qualtrim{u10/baseline/06-mapanything_me.pdf}{0.0}{0.0}
\qualtrim{u10/effort/01-loopvim_low_C16_R16.pdf}{0.0}{0.0}
\qualtrim{u10/effort/02-loopvim_med_C32_R16.pdf}{0.0}{0.0}
\qualtrim{u10/effort/03-loopvim_high_C64_R16.pdf}{0.0}{0.0}
\qualtrim{u10/effort/04-loopvim_xhigh_C64_R24.pdf}{0.0}{0.0}
\qualtrim{u10/effort/05-loopvim_max_C128_R24.pdf}{0.0}{0.0}
\qualtrim{u10/effort/06-loopvim_ultra_C128_R32.pdf}{0.0}{0.0}
\qualtrim{u11/baseline/02-dvlt_r16.pdf}{14.494}{2.998}
\qualtrim{u11/baseline/03-vggt_omega.pdf}{4.997}{0.0}
\qualtrim{u11/baseline/04-da3_giant.pdf}{23.491}{13.494}
\qualtrim{u11/baseline/05-pi3.pdf}{0.0}{0.0}
\qualtrim{u11/baseline/06-mapanything_me.pdf}{0.0}{0.0}
\qualtrim{u11/effort/01-loopvim_low_C16_R16.pdf}{4.997}{0.0}
\qualtrim{u11/effort/02-loopvim_med_C32_R16.pdf}{4.997}{0.0}
\qualtrim{u11/effort/03-loopvim_high_C64_R16.pdf}{4.997}{0.0}
\qualtrim{u11/effort/04-loopvim_xhigh_C64_R24.pdf}{4.997}{0.0}
\qualtrim{u11/effort/05-loopvim_max_C128_R24.pdf}{4.997}{0.0}
\qualtrim{u11/effort/06-loopvim_ultra_C128_R32.pdf}{4.997}{0.0}
\qualtrim{u12/baseline/02-dvlt_r16.pdf}{21.997}{6.999}
\qualtrim{u12/baseline/03-vggt_omega.pdf}{0.0}{0.0}
\qualtrim{u12/baseline/04-da3_giant.pdf}{0.0}{0.0}
\qualtrim{u12/baseline/05-pi3.pdf}{0.0}{0.0}
\qualtrim{u12/baseline/06-mapanything_me.pdf}{0.0}{0.0}
\qualtrim{u12/effort/01-loopvim_low_C16_R16.pdf}{0.0}{0.0}
\qualtrim{u12/effort/02-loopvim_med_C32_R16.pdf}{0.0}{0.0}
\qualtrim{u12/effort/03-loopvim_high_C64_R16.pdf}{0.0}{0.0}
\qualtrim{u12/effort/04-loopvim_xhigh_C64_R24.pdf}{0.0}{0.0}
\qualtrim{u12/effort/05-loopvim_max_C128_R24.pdf}{0.0}{0.0}
\qualtrim{u12/effort/06-loopvim_ultra_C128_R32.pdf}{0.0}{0.0}
\qualtrim{u13/baseline/02-dvlt_r16.pdf}{0.0}{0.0}
\qualtrim{u13/baseline/03-vggt_omega.pdf}{9.98}{45.929}
\qualtrim{u13/baseline/04-da3_giant.pdf}{8.482}{67.897}
\qualtrim{u13/baseline/05-pi3.pdf}{0.0}{52.919}
\qualtrim{u13/baseline/06-mapanything_me.pdf}{0.0}{15.472}
\qualtrim{u13/effort/01-loopvim_low_C16_R16.pdf}{0.0}{0.0}
\qualtrim{u13/effort/02-loopvim_med_C32_R16.pdf}{0.0}{0.0}
\qualtrim{u13/effort/03-loopvim_high_C64_R16.pdf}{0.0}{0.0}
\qualtrim{u13/effort/04-loopvim_xhigh_C64_R24.pdf}{0.0}{0.0}
\qualtrim{u13/effort/05-loopvim_max_C128_R24.pdf}{0.0}{0.0}
\qualtrim{u13/effort/06-loopvim_ultra_C128_R32.pdf}{0.0}{0.0}

\newcommand{\qualcroppedimage}[2]{\includegraphics[width=\qualpanelwidth,trim={#1},clip]{figures/qualitative/#2}}
\newcommand{\qualimage}[1]{\edef\qualtrimvalue{\csname qualtrim@#1\endcsname}\expandafter\qualcroppedimage\expandafter{\qualtrimvalue}{#1}}
\newcommand{\qualseparator}[1][6pt]{\par\vspace{\dimexpr#1+#1+0.4pt\relax}}
\newcommand{\qualpair}[2]{%
\begingroup
\setlength{\qualgap}{2pt}
\setlength{\qualpanelwidth}{\dimexpr(\linewidth-\qualleft-\numexpr#2-1\relax\qualgap-0.1pt)/#2\relax}
\begin{tikzpicture}[every node/.style={inner sep=0pt,outer sep=0pt},effort label/.style={font=\small\bfseries}]
\foreach \i in {1,...,#2}{%
  \pgfmathsetlengthmacro{\columnx}{\qualleft+(\i-0.5)*\qualpanelwidth+(\i-1)*\qualgap}
  \coordinate (column\i) at (\columnx,0);
}
\foreach \i/\baseline/\file in {1/DVLT/02-dvlt_r16,2/VGGT-Omega/03-vggt_omega,3/DA3-Giant/04-da3_giant,4/Pi3/05-pi3,5/MapAnything/06-mapanything_me}{%
  \ifnum#2=6
    \pgfmathtruncatemacro{\nextcolumn}{\i+1}
    \coordinate (baseanchor\i) at ($(column\i)!0.5!(column\nextcolumn)$);
  \else
    \coordinate (baseanchor\i) at (column\i);
  \fi
  \node[anchor=center] (baseimage\i) at (baseanchor\i) {\qualimage{#1/baseline/\file.pdf}};
}
\coordinate (baselinelabelrow) at ([yshift=-1pt]current bounding box.south);
\foreach \i/\baseline in {1/DVLT,2/VGGT-Omega,3/DA3-Giant,4/Pi3,5/MapAnything}{%
  \node[anchor=north,font=\footnotesize,text height=6pt,text depth=2pt] (baseline\i) at (baseimage\i |- baselinelabelrow) {\baseline};
}
\coordinate (effortrowtop) at ([yshift=-\qualnamesep]current bounding box.south);
\foreach \i/\preset/\capacity/\depth in {1/low/16/16,2/med/32/16,3/high/64/16,4/xhigh/64/24,5/max/128/24,6/ultra/128/32}{%
  \ifnum\i>#2\relax\else
    \node[anchor=north] (effort\i) at (column\i |- effortrowtop) {\qualimage{#1/effort/0\i-loopvim_\preset_C\capacity_R\depth.pdf}};
    \coordinate (stop\i) at ([yshift=-\qualtracksep]effort\i.south);
    \node[anchor=north,effort label,text=black!40,text height=7pt,text depth=2pt] (preset\i) at ([yshift=-\qualpresetsep]stop\i) {\preset};
  \fi
}
\node[anchor=west,effort label,text=black] (methodstart) at (effort1.west |- stop1)
  {\ifnum#2=6\relax\fontsize{7}{8}\selectfont\fi\method{}};
\fill[qualeffort1] ([xshift=4pt,yshift=-0.55pt]methodstart.east) rectangle ([yshift=0.55pt]stop1);
\draw[qualeffort#2,line width=1.1pt,-{Stealth[length=4.5pt,width=3.5pt]}]
  (stop#2) -- ([xshift=24pt]stop#2);
\pgfmathtruncatemacro{\lastsegment}{#2-1}
\foreach \i in {1,...,\lastsegment}{%
  \pgfmathtruncatemacro{\nextstop}{\i+1}
  \shade[left color=qualeffort\i,right color=qualeffort\nextstop]
    ([yshift=-0.55pt]stop\i) rectangle ([yshift=0.55pt]stop\nextstop);
}
\foreach \i in {1,...,#2}{%
  \filldraw[fill=qualeffort\i,draw=qualeffortink,line width=0.35pt]
    (stop\i) circle[radius=1.8pt];
}
\path[use as bounding box] (0,0) rectangle (effort#2.east |- current bounding box.south);
\end{tikzpicture}
\endgroup
}

\usepackage{needspace}
\usepackage{booktabs}
\usepackage{tabularx}
\usepackage{multirow}
\iflatexml\else
  \usepackage{tikz}
  \usetikzlibrary{arrows.meta,positioning,fit,calc}
\fi
\usepackage{algorithm}
\usepackage{algpseudocode}
\definecolor{memteal}{HTML}{008D81}
\definecolor{viewblue}{HTML}{3468B2}
\definecolor{mutedink}{HTML}{566174}
\newcommand{\method}{LoopViM}
\newcommand{\vx}{\mathbf{X}}
\newcommand{\vm}{\mathbf{M}}

\newcommand{\smax}{\operatorname{softmax}}
\newcommand{\concat}{\operatorname{concat}}
\newcommand{\LN}{\operatorname{LN}}
\newcommand{\MLP}{\operatorname{MLP}}
\usepackage{microtype}

\let\templateparagraph\paragraph
\edef\restoreparagraphpenalties{%
  \clubpenalty=\the\clubpenalty\relax
  \widowpenalty=\the\widowpenalty\relax
  \displaywidowpenalty=\the\displaywidowpenalty\relax}
\makeatletter
\newcommand{\bodyparagraphgap}{.4em}
\renewcommand\paragraph{\@startsection{paragraph}{4}{\z@}%
  {\bodyparagraphgap \@plus .1em \@minus .1em}{-1em}%
  {\normalfont\normalsize\bfseries}}
\makeatother
\AddToHook{cmd/appendix/before}{%
  \let\paragraph\templateparagraph\restoreparagraphpenalties
  \microtypesetup{activate=false}}

\newif\ifmainlayouttight
\mainlayouttighttrue
\edef\restorefloatspacing{%
  \textfloatsep=\the\textfloatsep\relax
  \dbltextfloatsep=\the\dbltextfloatsep\relax
  \floatsep=\the\floatsep\relax
  \dblfloatsep=\the\dblfloatsep\relax
  \intextsep=\the\intextsep\relax}
\edef\templatecaptionskip{\the\abovecaptionskip}
\newcommand{\compactdisplayspacing}{%
  \ifmainlayouttight
    \setlength{\abovedisplayskip}{5pt plus 2pt minus 2pt}%
    \setlength{\abovedisplayshortskip}{2pt plus 1pt minus 1pt}%
    \setlength{\belowdisplayskip}{6pt plus 2pt minus 2pt}%
    \setlength{\belowdisplayshortskip}{3pt plus 2pt minus 2pt}%
  \fi}
\AtBeginEnvironment{equation}{\compactdisplayspacing}
\AtBeginEnvironment{align}{\compactdisplayspacing}
\AddToHook{cmd/appendix/before}{%
  \mainlayouttightfalse\restorefloatspacing
  \captionsetup[figure]{skip=\templatecaptionskip}}

\definecolor{linkblue}{rgb}{0.21,0.49,0.74}
\usepackage[breaklinks,colorlinks,allcolors=linkblue]{hyperref}
\iflatexml
  \makeatletter
  \let\webalgorithmstep\ALG@step
  \makeatother
\fi
\usepackage[capitalize]{cleveref}
\crefname{section}{Sec.}{Secs.}
\Crefname{section}{Section}{Sections}
\crefname{table}{Tab.}{Tabs.}
\newcommand{\thetitle}{LoopViM: Looped Visual Memory Transformer}
\title{\thetitle}
\hypersetup{pdftitle={\thetitle}}
\definecolor{projectlink}{cmyk}{0,1,0,0}
\author{%
  \large Xingyu Chen\textsuperscript{1}\quad
  Yue Chen\textsuperscript{1}\quad
  Huachen Gao\textsuperscript{1}\quad
  Baorui Ma\textsuperscript{2}\quad
  Andreas Geiger\textsuperscript{3,4}\quad
  Anpei Chen\textsuperscript{1}\\[8pt]
  \normalsize
  \textsuperscript{1}Westlake University\qquad %
  \textsuperscript{2}Scalabot\qquad %
  \textsuperscript{3}University of T\"ubingen\qquad %
  \textsuperscript{4}KE:SAI\\[4pt]
  {\hypersetup{urlcolor=projectlink}\href{https://rover-xingyu.github.io/LoopViM}{\texttt{https://rover-xingyu.github.io/LoopViM}}}}
\hypersetup{pdfauthor={Xingyu Chen, Yue Chen, Huachen Gao, Baorui Ma, Andreas Geiger, Anpei Chen}}

\newcommand{\teasercaption}{\textbf{Efficient reasoning for coherent reconstruction.} Increasing \method{}'s \qualefforttext{} produces a coherent circular path at \texttt{med}. Higher presets further sharpen the geometry and reduce noise. The upper row compares five baselines. Compact global interaction makes deeper refinement affordable.}

\iflatexml
  \newcommand{\papergraphic}[2][]{\includegraphics[#1]{figures/web/#2.png}}
  \newcommand{\panellayout}[2]{#2}
  \newcommand{\widepanel}[1]{#1}
  \newcommand{\panelcaption}[1]{\caption}
\else
  \newcommand{\papergraphic}[2][]{\includegraphics[#1]{figures/#2.pdf}}
  \newcommand{\panellayout}[2]{#1}
  \newcommand{\widepanel}[1]{\twocolumn[{#1}]}
  \newcommand{\panelcaption}[1]{\captionof{#1}}
\fi

\begin{document}
\maketitle
\iflatexml
  \begin{figure}
    \centering
    \renewcommand{\qualefforttext}{reasoning effort}%
    \includegraphics[width=\linewidth]{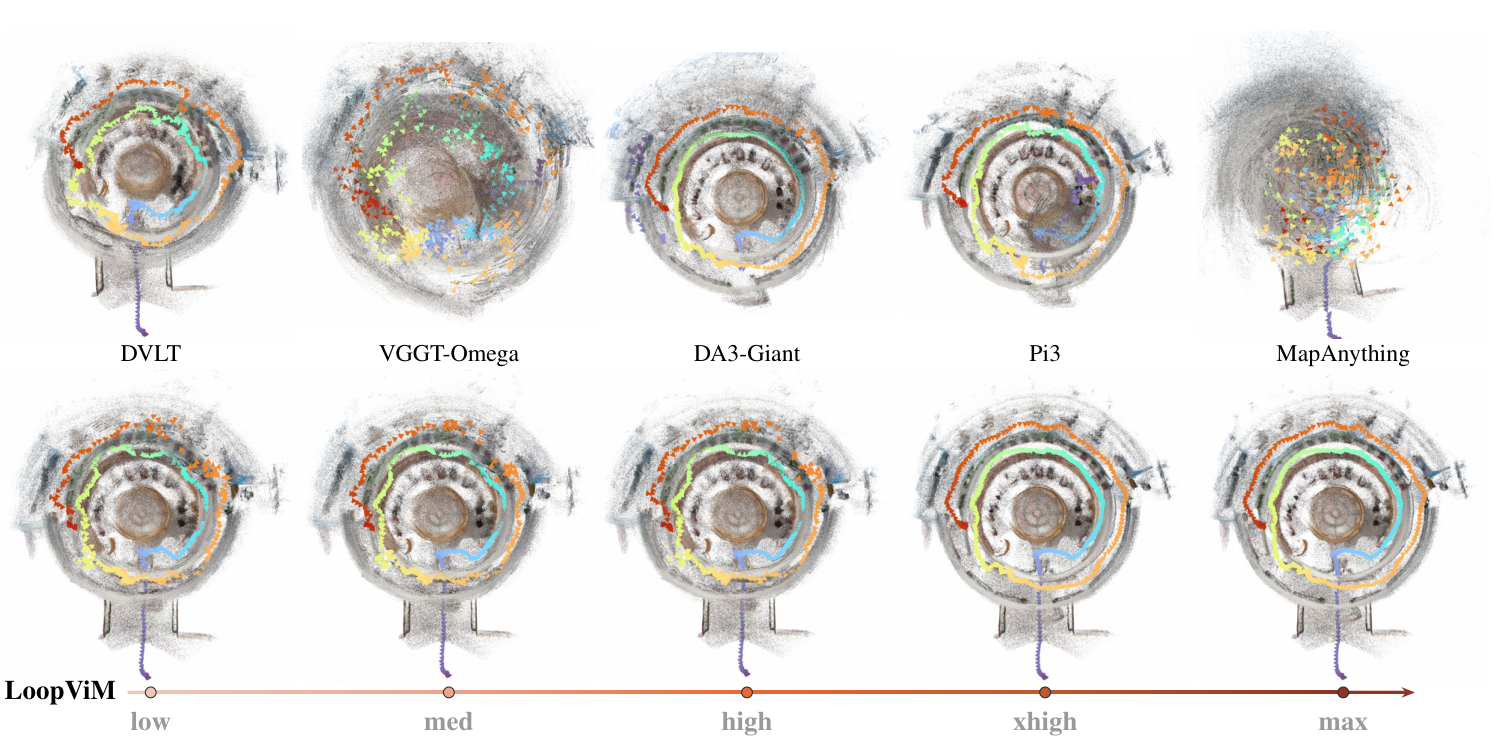}
    \caption{\teasercaption}\label{fig:qualitative-teaser}
  \end{figure}
\fi
\begingroup
\def\endabstract{\par}
\vspace*{1pt}
\begin{abstract}
Looped transformers reuse parameters for iterative reasoning, but full attention incurs costs linear in recurrent depth and quadratic in input token count. We introduce \method{}, a looped visual memory transformer that supports recurrent visual reasoning through a compact working memory while retaining dense features for fine-grained prediction. Initialized from sampled input features, the memory persists across recurrent iterations and is updated jointly with the dense features. At each iteration, it gathers evidence from the dense context and redistributes the resulting information to guide subsequent feature updates. Training a single model across memory capacities and recurrent depths enables both quantities to be adjusted at inference time. Experiments on multi-view 3D reconstruction show comparable quality to the full-attention recurrent baseline (DVLT) with $4.7\times$ less computation, or a $37.8\%$ higher mean task score at comparable compute. Runtime profiling at 1,000 views across five presets shows approximately $3\times$--$12\times$ speedups.\abstractcolumnbreak{}\linebreak These results position \mbox{compact working memory} as a practical interface for efficient \mbox{iterative spatial reasoning}.
\end{abstract}\par
\endgroup

\vfill
\panellayout{\noindent\begin{minipage}{\columnwidth}}{\begin{figure}}
\centering
\papergraphic[width=0.93\columnwidth]{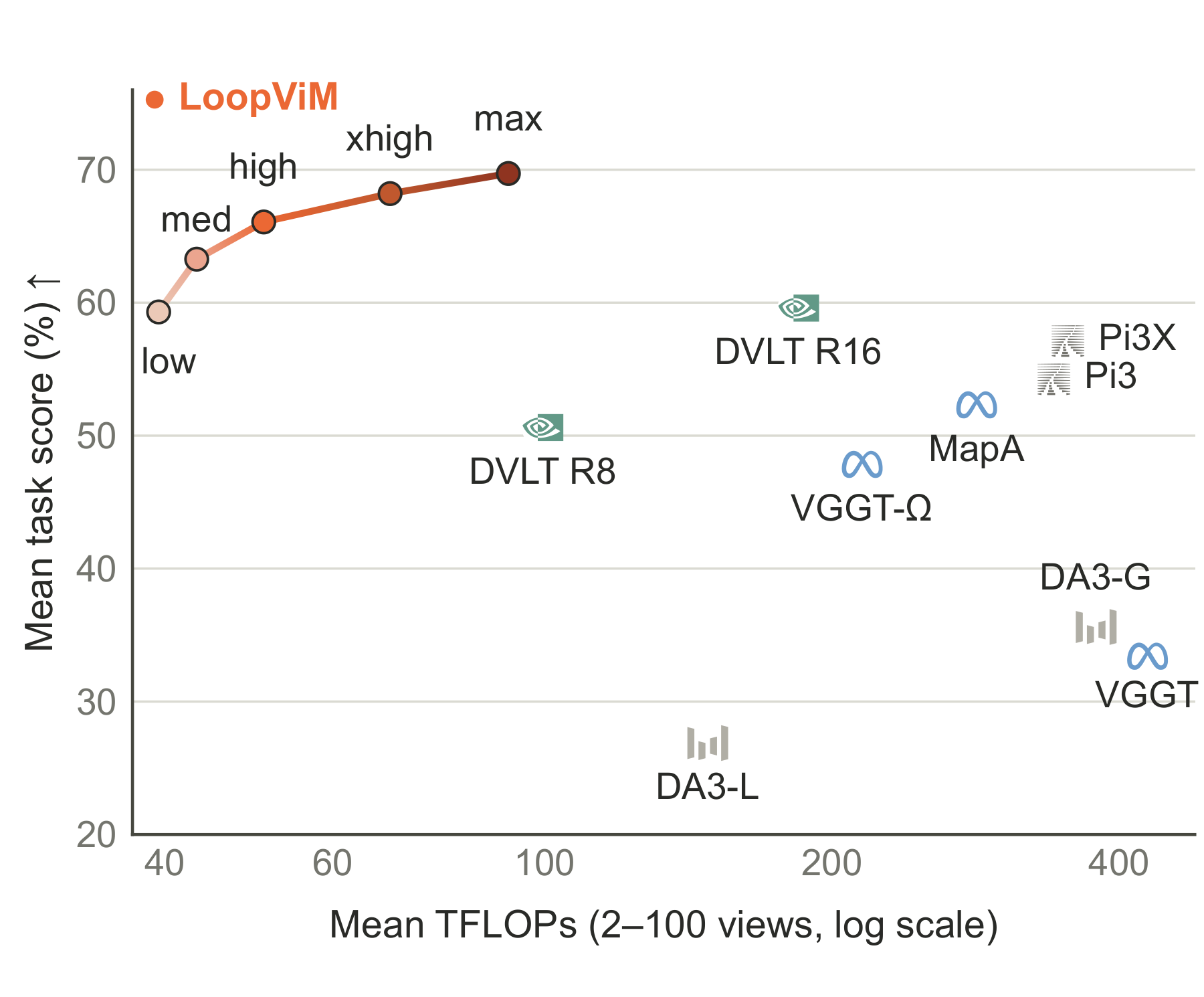}
\captionsetup{hypcap=false}
\panelcaption{figure}{\textbf{Five presets, one trained model.}
 Score averages point/depth inliers and pose AUC (\cref{tab:quality-results}); TFLOPs average over 2--100 views. DVLT is the full-attention recurrent baseline.}
\label{fig:compute-quality}
\vspace{2.55pt}
\panellayout{\end{minipage}}{\end{figure}}\par

\section{Introduction}
\label{sec:intro}
Many vision tasks, such as 3D scene understanding, video analysis, and visual navigation, require aggregating information across observations for image-level and pixel-level predictions.
These requirements create a computational tension: dense visual tokens preserve local detail within each observation, but global interaction across observations becomes increasingly expensive as image count or resolution grows.
We investigate whether the representation maintained for dense prediction can be separated from the state used for global communication, to enable more efficient reasoning and computation control.
\looseness=-1

Recent looped transformers~\cite{universal,latentthoughts} offer a direct way to refine predictions through repeated computation, akin to reasoning in large language models.
Repeatedly applying a shared update block increases recurrent depth without introducing separate parameters for each refinement step~\cite{recurrentdepth,dvlt}. DVLT~\cite{dvlt} applies this principle to multi-view reconstruction.
However, if every update performs global self-attention over $N$ dense context tokens, the quadratic attention term scales as $\mathcal{O}(RN^2)$ for $R$ recurrent steps.
Weight sharing therefore removes parameter growth with recurrent depth, but not the cost of repeatedly exchanging information over the dense token set.
The bottleneck arises because \emph{the same representation} serves two roles: preserving local information for dense prediction and supporting global communication.

\begin{figure}[t]
\centering
\papergraphic[width=\columnwidth]{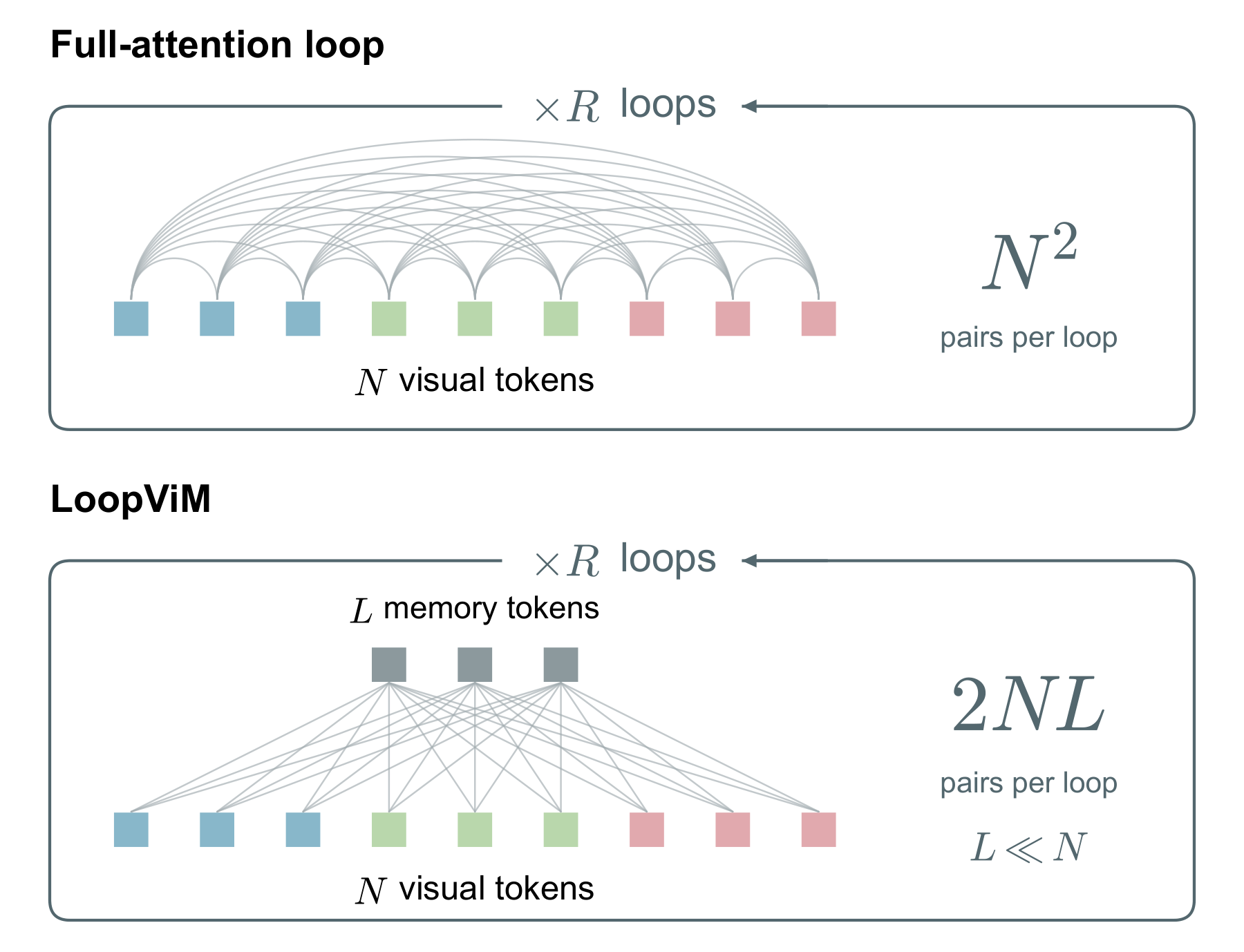}
\caption{\textbf{A compact working memory makes deeper spatial reasoning affordable.}
Global exchange uses $2NL$ token pairs per step instead of $N^2$, while retaining all $N$ visual tokens ($L\ll N$).
Both visual features and memory evolve; \cref{fig:implementation} shows the \mbox{full update}.\looseness=-1}
\label{fig:concept}
\end{figure}

These two roles need not use representations of the same size.
Dense visual tokens can retain the fine-grained features required by a downstream predictor, while a smaller set of memory tokens mediates global information exchange.
Exploiting this separation, we introduce \method{}, a looped visual memory transformer that jointly updates dense visual features and a compact persistent working memory.
The working memory shapes which visual evidence is gathered and how it is redistributed, while the exchanged values are refreshed from the current dense features at every iteration. Visual features and memory evolve jointly, allowing earlier computation to guide subsequent evidence exchange.
The recurrent memory operator acts on generic visual token representations; task-specific encoders and decoders determine how those representations are produced and used.
With $L\ll N$ memory tokens, global exchange scales as $\mathcal{O}(RNL)$ at fixed feature width, making additional refinement steps less expensive (\cref{fig:concept}).

This formulation exposes two complementary inference-time controls.
Memory capacity controls the size of the working memory used for global exchange, while recurrent depth specifies the number of shared update steps.
We train a single set of model weights across memory capacities and recurrent depths, enabling the same model to operate under different inference-time compute budgets.
Increasing memory capacity provides more memory tokens for each exchange but raises its per-iteration cost, whereas increasing depth introduces additional rounds of information exchange and refinement.
We therefore consider the two controls jointly and use multi-metric Pareto analysis to select five representative presets, from \texttt{low} to \texttt{max} (\cref{fig:compute-quality,tab:quality-results}).

We instantiate and evaluate the framework on multi-view 3D reconstruction, predicting scene geometry and camera poses from input images.
This task stresses both sides of the proposed separation: information must be integrated across a potentially large collection of images, while dense visual features must preserve the spatial detail required for geometric prediction.
A surface occluded in one view may be visible in another, and a coherent reconstruction must reconcile cross-view correspondences, camera relationships, and scene geometry.
Repeated updates allow these coupled scene representations to be refined, with persistent working memory carrying state that shapes subsequent evidence exchange.
Recent feed-forward systems learn this integration directly from image collections~\cite{dust3r,vggt,keetha2026mapanything}, but typically use a fixed sequence of processing blocks and provide no explicit control over refinement depth at inference.

\cref{fig:compute-quality} summarizes the resulting quality and compute trade-off.
The five \method{} presets share the same model weights and vary only in memory capacity and recurrent depth.
Together, they establish a new state-of-the-art inference frontier: increasing reasoning effort improves the aggregate reconstruction score, while all five presets use fewer mean TFLOPs than the evaluated baselines.
The higher-effort presets also achieve the best overall task scores. At comparable quality, low uses $4.7\times$ less computation than DVLT with 16 recurrent steps; at comparable compute, max improves the mean task score over DVLT with 8 steps by $37.8\%$.
Across the five presets, runtime profiling at 1,000 views shows approximately $3\times$--$12\times$ speedups over the full-attention recurrent baseline DVLT with 16 steps (\cref{fig:efficiency}).

In summary, we make the following contributions:
\begin{itemize}
    \item We find that compact persistent working memory supports recurrent visual reasoning while preserving dense prediction states, and introduce a looped visual memory transformer to realize this separation.
    \item We train a single model across memory capacities and recurrent depths, providing two complementary controls over inference-time computation at fixed model weights.
    \item We instantiate the framework for multi-view 3D reconstruction and establish a new quality--compute frontier, with geometric refinement as reasoning effort increases.
\end{itemize}

\vspace{-2pt}
\section{Related Work}
\label{sec:related}

\paragraph{Recurrent computation and test-time depth.}
Weight-tied transformers increase computational depth by repeatedly applying shared transformations, avoiding a separate set of parameters for every update~\cite{universal,recurrentdepth,latentthoughts,ouro,relaxedrecursive,retrofittedrecurrence}.
Language-model studies further examine how fixed parameters can support additional inference-time computation through generated tokens, sampling, auxiliary positions, or continuous latent states~\cite{cot,selfconsistency,snelltestcompute,pausetokens,coconut}.
Adaptive variants route tokens through different numbers of updates or condition their trajectories on a computation budget~\cite{mixtureofrecursions,loopformer}, while controlled studies report both gains from deeper composition and degradation from excessive iteration~\cite{loopthinkgeneralize,recurrenceworth,parcae}.
In vision, recurrent computation has been used for iterative estimation~\cite{iterativeestimation,uncannyrecurrence}, visual reasoning~\cite{loopvit}, representation distillation~\cite{raptor}, and reconstruction~\cite{dvlt}.
These approaches decouple parameter count from the number of updates, but do not by themselves reduce the cost of the state processed at each update.
In DVLT~\cite{dvlt}, shared local and full global attention repeatedly process dense visual tokens.
Our focus is therefore complementary: making recurrent global exchange efficient while preserving the dense state needed for prediction and training across both memory capacities and depths.

\paragraph{Compact latent interfaces.}
Set Transformer reduces set self-attention through inducing-point interactions~\cite{settransformer}, while Perceiver repeatedly distills input information into a compact latent bottleneck~\cite{perceiver}. Recurrent Interface Networks (RINs) place global computation in latent self-attention and use cross-attention to read and write data tokens, with latent self-conditioning across diffusion steps~\cite{rin}. Agent Attention aggregates and broadcasts information through a small set of agent tokens~\cite{agentattention}. \method{} uses compact mediation within a shared recurrent visual core: a persistent working memory supplies separate projections for gathering and redistributing current visual evidence and evolves alongside the dense prediction state, with capacity and recurrent depth adjustable in one trained model. Memory is initialized from input features; \cref{sec:ablations} examines initialization and dual-address exchange.
\looseness=-1

\paragraph{Efficient multi-view reconstruction.}
Feed-forward reconstruction models relate visual observations through pairwise pointmaps~\cite{dust3r,mast3r} or joint prediction over image collections~\cite{fast3r,mvdust3r,must3r,vggt,pi3,da3,keetha2026mapanything}.
Their predictions can also be assembled through global alignment or relative geometric constraints~\cite{mast3rsfm,light3rsfm,r3}.
Scaling these models to larger collections has motivated token merging and cached merge decisions~\cite{fastvggt,litevggt}, asymmetric compression of query and context features~\cite{spark3r}, sparse attention~\cite{blocksparsevggt}, and register-mediated communication~\cite{vggtomega}.
These strategies reduce the cost of a fixed feed-forward computation by modifying the token set, the interaction pattern, or the representation assigned to each input. Unlike VGGT-Omega~\cite{vggtomega}, which uses register-mediated global layers, \method{} uses persistent working memory for every recurrent global exchange while retaining dense visual tokens.

Scene-memory methods preserve evidence across incoming observations.
Spann3R uses an external spatial memory~\cite{wang2025spann3r}; CUT3R updates a persistent state~\cite{cut3r}; and Point3R links memory pointers to 3D scene positions~\cite{point3r}.
For longer sequences, WinT3R combines sliding-window reconstruction with a global camera-token pool~\cite{wint3r}, while LONG3R maintains memory for streaming reconstruction~\cite{long3r}.
TTT3R formulates recurrent reconstruction as test-time training and adapts memory updates using alignment confidence~\cite{ttt3r}.
In \method{}, memory serves as a compact communication state within recurrent processing of a fixed input collection.
It evolves jointly with dense visual features and shapes later evidence exchange, while task-specific encoders and decoders connect the shared recurrent core to reconstruction.

\vspace{-2pt}
\section{Looped Visual Memory Transformer}
\label{sec:method}

\begin{figure*}[t]
\centering
\papergraphic[width=\textwidth]{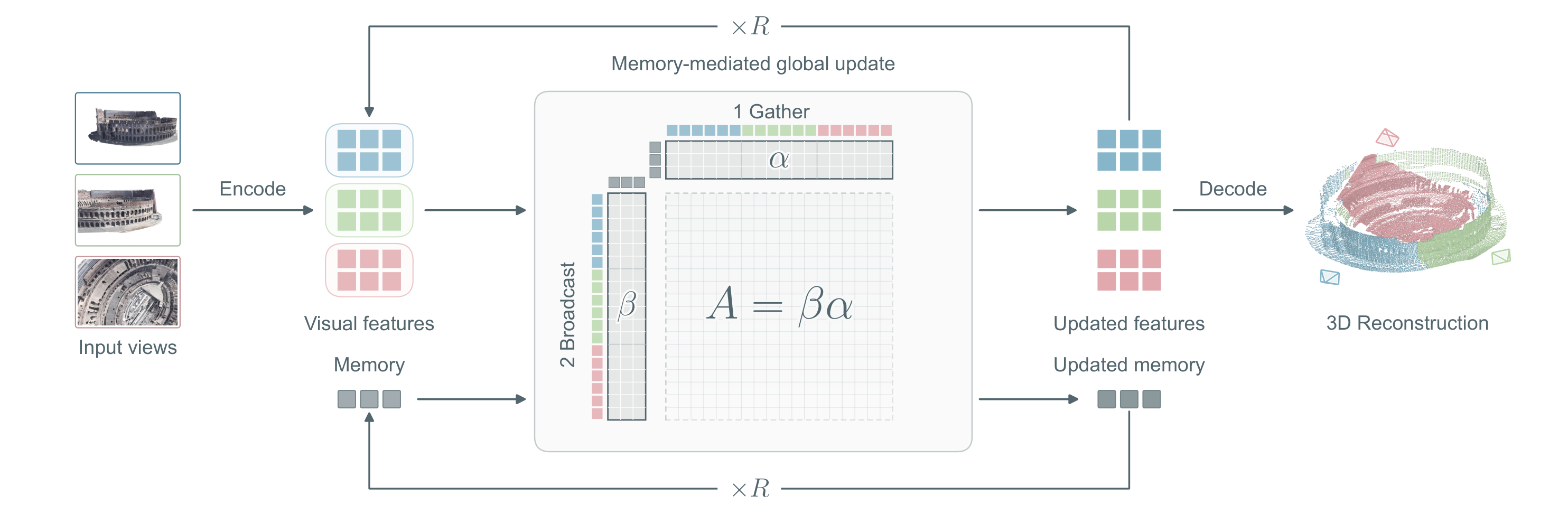}
\caption{\textbf{Implementing reasoning through working memory.}
A task-specific encoder processes each observation once. Each of $R$ shared iterations performs a local visual update, Gather/Broadcast through memory, and a joint update of visual and memory states.
Gather $\alpha$ (top) and Broadcast $\beta$ (left) form a learned low-rank global interaction $A=\beta\alpha$ (center). Both states recur, and only the final dense state feeds the readout. Memory is initialized after the first local update.}
\label{fig:implementation}
\end{figure*}

Let $\mathcal O=\{\mathcal O_s\}_{s=1}^{S}$ denote a collection of $S$ visual observations, such as input images.
A task-specific encoder maps each observation to a group of visual tokens.
Concatenating these groups gives the initial dense state
\begin{equation}
\vx_0=\operatorname{Concat}_{s=1}^{S}\mathcal E_\phi(\mathcal O_s)
\in\mathbb R^{N\times d}
\label{eq:generic-encoding}
\end{equation}
where $N$ is the total number of dense tokens and $d$ is their feature dimension.
The recurrent core retains the observation-level grouping.
Throughout recurrent reasoning, \method{} maintains a dense visual state $\vx_r\in\mathbb R^{N\times d}$ and a compact working memory $\vm_r\in\mathbb R^{L\times d}$.
The dense state retains fine-grained information for prediction, while memory provides a persistent interface for exchange across observations.

The same local and global operators are reused over $R$ iterations:
\begin{align}
\overline{\vx}_r &= \operatorname{Local}(\vx_{r-1})\label{eq:overview-local}\\
(\mathbf G_r,\mathbf B_r) &= \operatorname{Exchange}(\overline{\vx}_r,\vm_{r-1})\label{eq:overview-address}\\
(\vx_r,\vm_r) &= \operatorname{Update}(\overline{\vx}_r,\vm_{r-1},\mathbf B_r,\mathbf G_r)\label{eq:overview-update}
\end{align}
Exchange gathers visual evidence into memory and broadcasts it back to the dense state; Update integrates these messages into both recurrent states.
\begingroup
Here $\mathbf G_r\in\mathbb R^{L\times d}$ and $\mathbf B_r\in\mathbb R^{N\times d}$ are the gathered and broadcast messages after head concatenation.
The first iteration constructs $\vm_0$ after local refinement.
A task-specific decoder reads the final dense state:
\begin{equation}
\widehat{\mathcal Y}=\mathcal D_\psi(\vx_R)
\label{eq:generic-readout}
\end{equation}
\endgroup
Memory therefore affects prediction by shaping the \mbox{recurrent computation}.

\subsection{Recurrent Visual--Memory Interaction}
\label{sec:recurrent-interaction}
The local and global operators have distinct parameters, with each shared across iterations.
Local refinement applies self-attention independently within each observation group. Global exchange gathers evidence across observation groups and broadcasts it back through memory. The complete block implementation is given in \cref{sec:supp-joint-update}.

\paragraph{Memory initialization.}

A task-specific initializer selects a compact set of features from the first locally refined \mbox{dense state:}
\looseness=-1
\begin{equation}
\vm_0=\operatorname{Init}_{L}(\overline{\vx}_1)\in\mathbb R^{L\times d}
\label{eq:generic-memory-initialization}
\end{equation}
Initialization occurs once; all memory features then evolve across iterations while their count stays fixed.
The reconstruction-specific allocation is given in \cref{sec:reconstruction-instantiation}.

\paragraph{Gather and Broadcast.}
\label{sec:gather-broadcast}
The global operator exchanges information between the locally refined dense state $\overline{\vx}_r$ and the incoming memory $\vm_{r-1}$.
It first gathers visual evidence into memory and then broadcasts different mixtures of that evidence back to the dense tokens.

For clarity, we write one attention head and absorb the standard attention scaling into the queries.
Let $Q_X,K_X,V_X$ denote projections of the visual state and $Q_M,K_M$ projections of incoming memory; full normalization and scaling definitions appear in \cref{sec:supp-joint-update}.

\paragraph{Gather.}
Memory queries attend to dense visual keys and collect the corresponding visual values:
\begin{equation}
\alpha_r=\smax\!\left(Q_M K_X^\top\right),\quad
G_r=\alpha_r V_X
\label{eq:gather}
\end{equation}
Each memory token gathers a different weighted combination of current dense values.
Because its query comes from incoming memory, the persistent state conditions which evidence is collected.

\paragraph{Broadcast.}
Dense queries address memory keys and retrieve mixtures of the gathered evidence:
\begin{equation}
\beta_r=\smax\!\left(Q_X K_M^\top\right),\quad
B_r=\beta_r G_r
\label{eq:broadcast}
\end{equation}
Softmax is row-wise, giving Gather weights $\alpha_r\in\mathbb R^{L\times N}$ and Broadcast weights $\beta_r\in\mathbb R^{N\times L}$.
Concatenating the head outputs gives the full-width messages $\mathbf G_r$ and $\mathbf B_r$ in \cref{eq:overview-address}.
Both memory addresses, $Q_M$ and $K_M$, are projected from $\vm_{r-1}$ before either state is updated; Broadcast uses the freshly gathered $G_r=\alpha_r V_X$ as its values. This \emph{dual-address exchange} learns separate rules for collecting and redistributing evidence.

Gather and Broadcast enable dense global information exchange through a compact memory, forming a learned low-rank interaction:
\begin{equation}
A_r=\beta_r\alpha_r\in\mathbb R^{N\times N}
\label{eq:global-interaction}
\end{equation}
In \cref{fig:implementation}, the top and left rectangles show Gather $\alpha$ and Broadcast $\beta$, with their product $A$ at the center.

A shared output projection and residual/MLP update integrate both messages with their incoming states, producing $(\vx_r,\vm_r)$ in \cref{eq:overview-update}. The updated memory then supplies the addresses for the next iteration, allowing prior computation to shape subsequent evidence exchange. The full update is given in \cref{sec:supp-joint-update}.

\subsection{Inference-Time Control and Complexity}
\label{sec:controls-and-complexity}
Memory length $L$ controls the size of each exchange, and recurrent depth $R$ controls the number of shared updates.
We train one model across memory capacities and recurrent depths. Shared projections and token-wise operations support different memory lengths without introducing configuration-specific parameters; changing $R$ reuses the same operators for a different number of steps.
A larger memory provides more memory tokens for each exchange, whereas greater recurrent depth provides more opportunities to refine and reuse both states.
Training losses are applied to the final dense readout, with gradients propagated through the complete unrolled computation.
Sampling distributions and optimization are specified in \cref{sec:supp-training-sampling,sec:supp-protocol}.

Over $R$ iterations, dense global attention has an attention-multiplication cost $\mathcal O(RN^2d)$, while Gather/Broadcast uses $\mathcal O(RNLd)$.
The corresponding exact global \mbox{token-pair ratio is}
\looseness=-1
\begingroup
\begin{equation}
\frac{2RNL}{RN^2}=\frac{2L}{N}
\label{eq:generic-cost-ratio}
\end{equation}
\endgroup
Each iteration also includes local attention, dense projections and MLPs, and processing on memory tokens.
Encoder, decoder and postprocessing costs contribute to end-to-end runtime; \cref{sec:supp-cost} gives the cost decomposition.

\Needspace{6\baselineskip}
\subsection{\texorpdfstring{Instantiation for 3D Reconstruction}{Instantiation for 3D Reconstruction}}
\label{sec:reconstruction-instantiation}
We instantiate the framework by treating each input image as one observation. A DINOv2-initialized ViT-B/14~\cite{oquab2023dinov2} encodes each image and is fine-tuned with the reconstruction model.
Each view contributes $P$ patch tokens, one camera token, and four register tokens, giving $N=S(P+5)$ visual tokens.
After the first local update, memory is initialized with $SC$ patch features sampled without replacement across all views and copies of the $5S$ camera/register features:
\begin{equation}
\begin{aligned}
\vm_0&=\concat\!\big(\operatorname{Sample}_{SC}(\overline{\vx}_{1,\mathrm{patch}}),
\overline{\vx}_{1,\mathrm{special}}\big)\\
L&=S(C+5)
\end{aligned}
\label{eq:memory-initialization}
\end{equation}
Capacity $C$ is a per-view-equivalent patch budget; the sample need not contain exactly $C$ patches from each view.
The special tokens remain in the visual state and evolve separately from their memory copies. These copies ensure that every view contributes features to memory, independently of the random patch sample.
With this allocation, the global token-pair ratio in \cref{eq:generic-cost-ratio} becomes $2(C+5)/(P+5)$. We use $C\in\{16,32,64,128\}$ in our experiments. At fixed $C$ and $P$, both global terms scale quadratically with \mbox{view count $S$}.
\looseness=-1

Ray and depth decoders read the final visual state to reconstruct world points; camera poses are fitted from the predicted rays. A separate camera head supplies auxiliary training supervision.
The evaluation protocol is in \cref{sec:setup}; architecture and supervision details are in \cref{sec:supp-algorithm,sec:supp-protocol}.

\renewcommand{\bodyparagraphgap}{.6em}
\section{Experiments}
\label{sec:experiments}

We first evaluate reconstruction quality against computational cost (\cref{sec:quality}). We then examine how memory capacity and recurrent depth affect prediction quality, cross-view attention, and reconstructed geometry (\cref{sec:spatial-analysis}). Finally, we measure runtime and GPU-memory costs (\cref{sec:runtime}) and isolate the contributions of the memory design through controlled ablations (\cref{sec:ablations}).

\subsection{Evaluation setup}
\label{sec:setup}

\paragraph{Model and inference budgets.}
All 16 capacity--depth configurations share one checkpoint trained in four stages on 32 H100 GPUs; \cref{sec:supp-protocol} gives the training data, losses, and complete schedule. At inference, we evaluate the grid $C\in\{16,32,64,128\}$ and $R\in\{8,16,24,32\}$ without separate training. Capacity $C$ sets the per-view-equivalent memory budget, with $L=S(C+5)$ memory tokens, while depth $R$ sets the number of recurrent iterations.
For comparisons with other methods, we report five representative presets: low=C16/R16, med=C32/R16, high=C64/R16, xhigh=C64/R24, and max=C128/R24. These span progressively larger computation budgets and are selected through multi-metric Pareto analysis of the three-dataset benchmark results. The selection procedure is detailed in \cref{sec:supp-operating-points}; \cref{fig:quality} shows the full 16-configuration sweep.

\paragraph{Quality evaluation and baselines.}
Following the dense multi-view benchmark protocol of MapAnything~\cite{keetha2026mapanything}, we evaluate ETH3D~\cite{schops2017eth3d}, ScanNet++~\cite{yeshwanth2023scannetpp}, and TartanAirV2-WB from the TartanAir family~\cite{wang2020tartanair}, using eight view counts from 2 to 100. Each aggregate metric averages the three datasets equally, followed by an equal average over the eight view counts. The main table reports point and depth inlier rates at the ratio threshold $1.03$, and pose AUC up to $5^\circ$, all in percent (higher is better). For overview plots, mean task score is the arithmetic mean of these three metrics on a 0--100 scale. This custom summary weights the three tasks equally; full six-metric results are provided in \cref{sec:supp-results}, including \cref{fig:supp-compute-quality,fig:supp-capacity-depth,fig:supp-benchmark}. Dataset construction, preprocessing, and metric definitions are given in \cref{sec:supp-eval}.

We compare the five \method{} presets with nine baseline configurations: DVLT at $R=8$ and $16$~\cite{dvlt}, VGGT-Omega~\cite{vggtomega}, VGGT~\cite{vggt}, DA3-Giant and DA3-Large~\cite{da3}, Pi3 and Pi3X~\cite{pi3}, and MapAnything~\cite{keetha2026mapanything}. The ray-based DVLT variant, native input sizes, and other reproduction details are specified in \cref{sec:supp-protocol}.

\paragraph{Computation and profiling.}
Mean TFLOPs count operations per input collection, averaged equally over the eight quality-evaluation view counts. Counts include matrix, convolution, and attention operations across the model, excluding pointwise operations and wrapper postprocessing. Runtime and peak allocated GPU memory are measured separately on synthetic RGB inputs with batch size one and BF16 autocast on an H100 80GB GPU. Timing includes the complete inference wrapper and geometry postprocessing. Quality evaluation covers 2--100 views, whereas profiling uses 100, 200, 500, 750, and 1,000 views. Input sizes, decoder chunking, operation counts, and timing repetitions are specified in \cref{sec:supp-resources}.

\subsection{Reconstruction quality and budget controls}
\label{sec:quality}

\cref{tab:quality-results} compares reconstruction quality and computation across the five presets and nine baseline configurations; \cref{fig:compute-quality} summarizes the same tradeoff using mean task score. All five presets use fewer mean counted FLOPs than the evaluated baselines, while med and the higher-budget presets exceed every baseline on all three reported task metrics.

\begin{table}[!t]
\centering
\captionsetup{position=top,skip=4pt}
\caption{\textbf{Aggregate reconstruction quality and computation.}
Best values are \textbf{bold}; second-best values are \underline{underlined}, including ties.
Each quality metric is averaged equally over ETH3D, ScanNet++, and TartanAirV2-WB, then over eight view counts from 2 to 100. Inlier thresholds are $1.03$. Mean TFLOPs measure a full input collection with the same view-count weights. All five \method{} presets share the same weights.}
\label{tab:quality-results}
\footnotesize
\setlength{\tabcolsep}{1.5pt}
\renewcommand{\arraystretch}{1.08}
{
\newcommand{\presetlabel}[3]{\makebox[2.6em][l]{#1}\hspace{0.25em}\makebox[2.2em][l]{C#2}\hspace{0.3em}/\hspace{0.3em}R#3}
\begin{tabular*}{\columnwidth}{@{\extracolsep{\fill}}l rrrr@{}}
\toprule
Method & \shortstack[r]{Points\\Inliers\\(\%) $\uparrow$} & \shortstack[r]{Pose\\AUC@5\\(\%) $\uparrow$} & \shortstack[r]{Depth\\Inliers\\(\%) $\uparrow$} & \shortstack[r]{Mean\\TFLOPs\\$\downarrow$}\\
\midrule
MapAnything & 58.2 & 51.4 & 47.3 & 283.6\\
Pi3X & 62.8 & 55.2 & 53.4 & 353.5\\
Pi3 & 59.4 & 53.4 & 50.0 & 341.7\\
DA3-Large & 34.8 & 22.3 & 23.5 & 148.2\\
DA3-Giant & 42.2 & 33.0 & 31.7 & 378.4\\
VGGT & 43.4 & 28.8 & 28.1 & 428.3\\
VGGT-Omega & 57.8 & 44.7 & 41.0 & 215.2\\
DVLT R8 & 55.9 & 49.0 & 47.0 & 99.6\\
DVLT R16 & 63.9 & 60.2 & 54.6 & 184.6\\
\midrule
\multicolumn{5}{@{}l}{\textbf{\method{}}}\\
\presetlabel{low}{16}{16} & 64.6 & 59.4 & 53.9 & \textbf{39.4}\\
\presetlabel{med}{32}{16} & 68.3 & 64.1 & 57.4 & \underline{43.2}\\
\presetlabel{high}{64}{16} & 70.8 & 67.5 & 59.9 & 50.8\\
\presetlabel{xhigh}{64}{24} & \underline{72.3} & \underline{70.7} & \underline{61.6} & 68.9\\
\presetlabel{max}{128}{24} & \textbf{73.8} & \textbf{72.3} & \textbf{63.1} & 91.6\\
\bottomrule
\end{tabular*}}
\end{table}

\paragraph{An economical preset.}
At med (C32/R16), point inlier rate, pose AUC, and depth inlier rate increase from DVLT R16's 63.9/60.2/54.6\% to 68.3/64.1/57.4\%, while using $23.4\%$ of its mean counted FLOPs. Thus, the advantage is already present at the same recurrent depth. The complete six-metric comparison and view-count curves are in \cref{fig:supp-compute-quality,fig:supp-benchmark}. We next examine how changing capacity and depth produces different operating points within this single model.

\subsection{Effects of inference-time computation}
\label{sec:spatial-analysis}

We examine how capacity and depth affect quality, then inspect attention within a recurrent rollout and final geometry across inference budgets.

\begin{figure}[!t]
\captionsetup[subfigure]{font={footnotesize,sf},labelformat=parens,labelsep=none,skip=3bp}
\centering
\papergraphic[width=\linewidth]{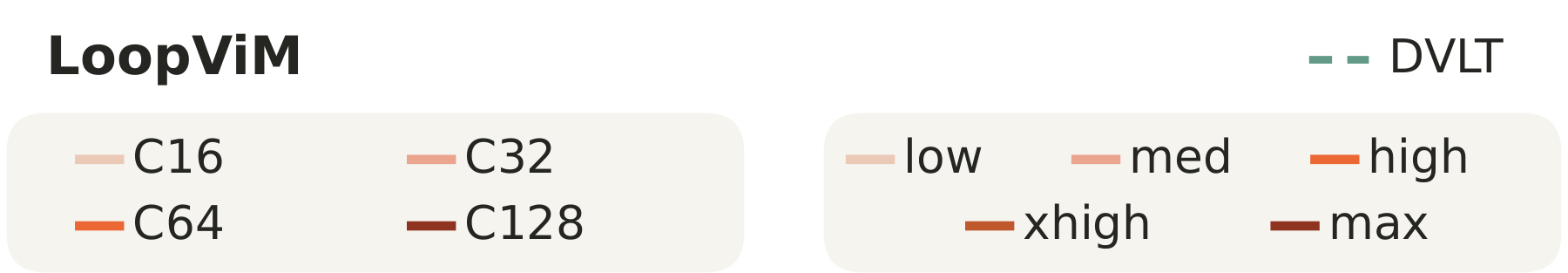}%
\par\vspace{3bp}
\iflatexml
\begin{subfigure}{.48\linewidth}
  \papergraphic[width=\linewidth]{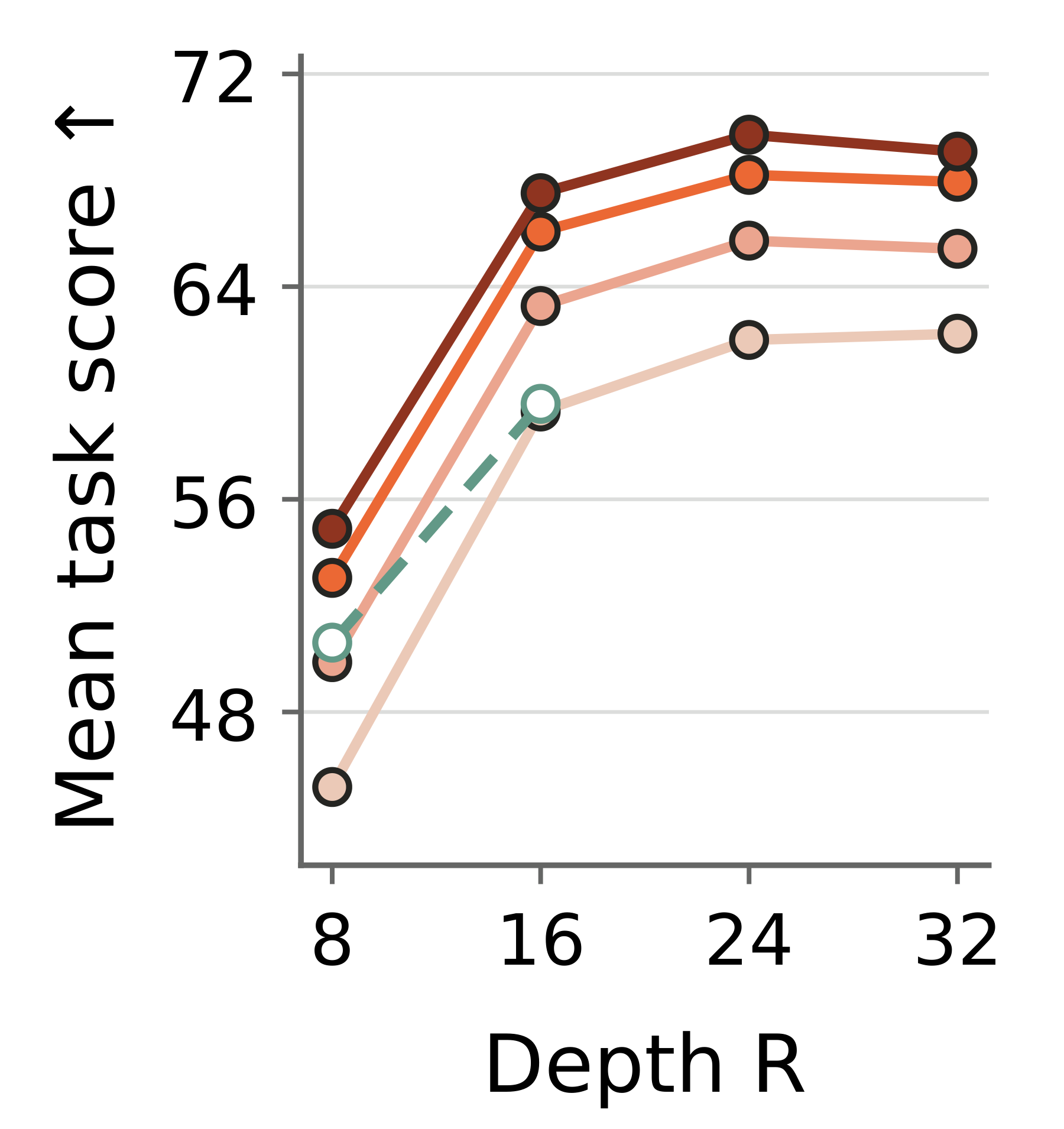}
  \caption{}\label{fig:quality}
\end{subfigure}
\begin{subfigure}{.48\linewidth}
  \papergraphic[width=\linewidth]{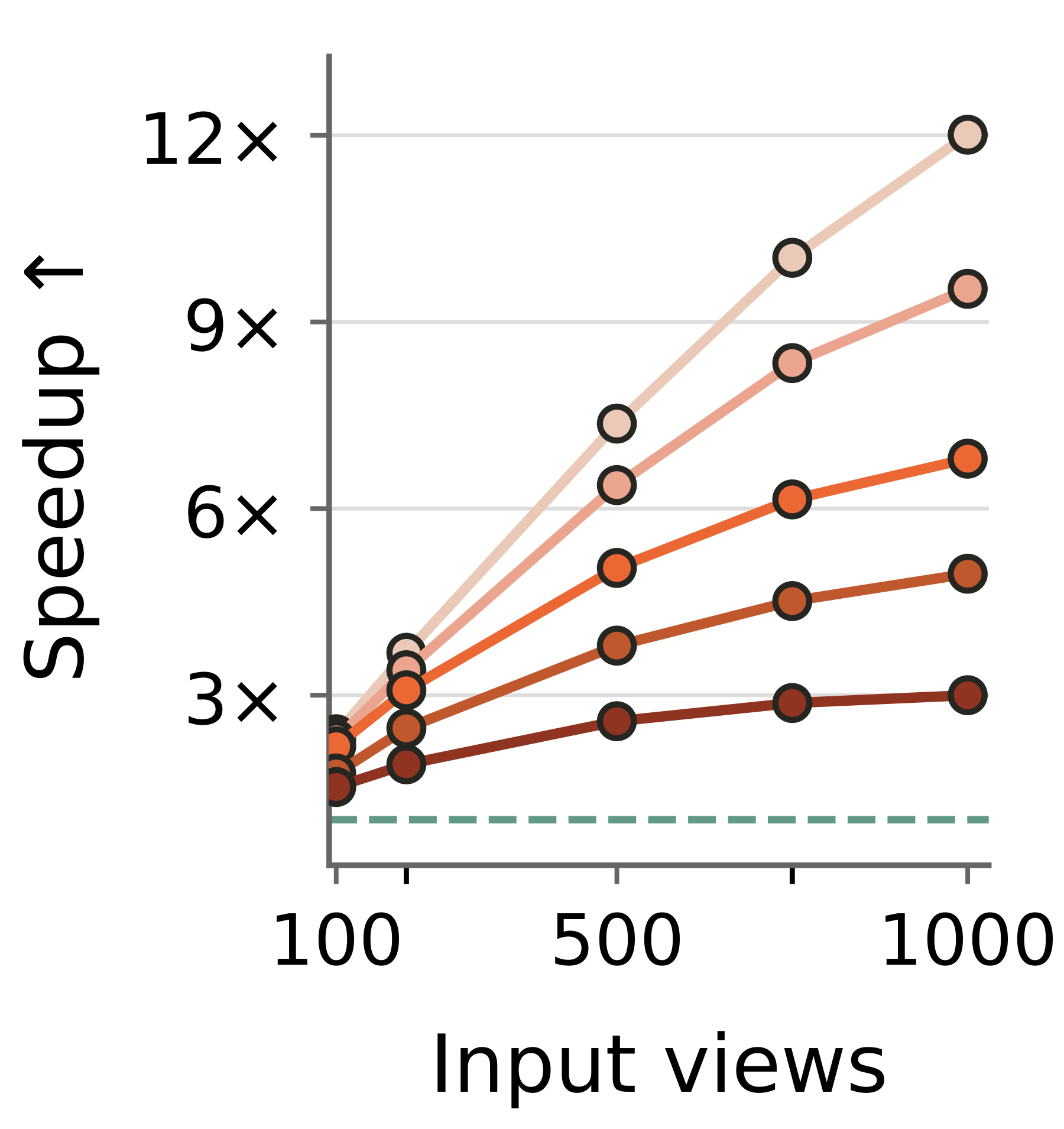}
  \caption{}\label{fig:efficiency}
\end{subfigure}
\else
\begin{subfigure}[t]{\dimexpr(\columnwidth-10bp)/2\relax}
\centering
\leavevmode\phantomsubcaption\label{fig:quality}%
\begin{tikzpicture}[baseline=(panel.south)]
\node[anchor=south west,inner sep=0pt,outer sep=0pt] (panel) at (0,0)
  {\papergraphic[width=\linewidth]{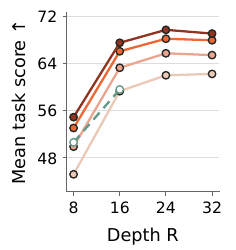}};
\node[overlay,anchor=north west,inner sep=1pt,outer sep=0pt,fill=white,
  font=\sffamily\footnotesize\bfseries] at ([xshift=35bp,yshift=-14bp]panel.north west)
  {\color[HTML]{252522}(\thesubfigure)};
\end{tikzpicture}%
\end{subfigure}\hfill%
\begin{subfigure}[t]{\dimexpr(\columnwidth-10bp)/2\relax}
\centering
\leavevmode\phantomsubcaption\label{fig:efficiency}%
\begin{tikzpicture}[baseline=(panel.south)]
\node[anchor=south west,inner sep=0pt,outer sep=0pt] (panel) at (0,0)
  {\papergraphic[width=\linewidth]{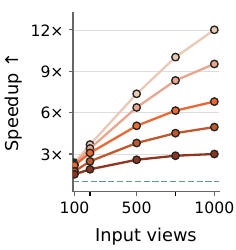}};
\node[overlay,anchor=north west,inner sep=1pt,outer sep=0pt,fill=white,
  font=\sffamily\footnotesize\bfseries] at ([xshift=38bp,yshift=-14bp]panel.north west)
  {\color[HTML]{252522}(\thesubfigure)};
\end{tikzpicture}%
\end{subfigure}
\fi
\caption{\textbf{(a)} \textbf{Capacity and depth control aggregate task performance.}
All 16 settings share model weights; the left legend group identifies memory capacity. Mean task score improves from $R=8$ to $24$ at every capacity; the change from $24$ to $32$ is small and capacity-dependent. DVLT is shown only at its two measured depths. All six quality-metric curves are in \cref{fig:supp-capacity-depth}.
\textbf{(b)} \textbf{Speedup across input scales.}
Each ratio divides mean DVLT R16 runtime by mean preset runtime at the same view count; the dashed line denotes equal runtime. The right legend group identifies the five presets. Measurements follow the profiling protocol in \cref{sec:supp-resources}.}
\label{fig:budget-overview}
\end{figure}

\paragraph{Capacity at fixed depth.}
The low, med, and high presets hold depth at $R=16$ while increasing capacity from C16 to C32 to C64. All three task metrics improve across these settings (\cref{tab:quality-results}). This comparison isolates the benefit of a larger memory interface without additional recurrent updates. Capacity therefore provides a separate control over prediction quality alongside the depth sweep below.

\paragraph{Depth gains and saturation.}
\cref{fig:quality} shows that increasing depth from 8 to 24 improves mean task score at every capacity. From 24 to 32, the score increases slightly at C16 and declines slightly at C32, C64, and C128. The selected deeper presets consequently use $R=24$, with 25\% fewer recurrent updates than $R=32$. Together, the capacity and depth results show two ways to allocate computation: enlarging the interface used in each exchange and applying additional rounds of integration and refinement.

\begin{figure}[!t]
\centering
\papergraphic[width=\columnwidth]{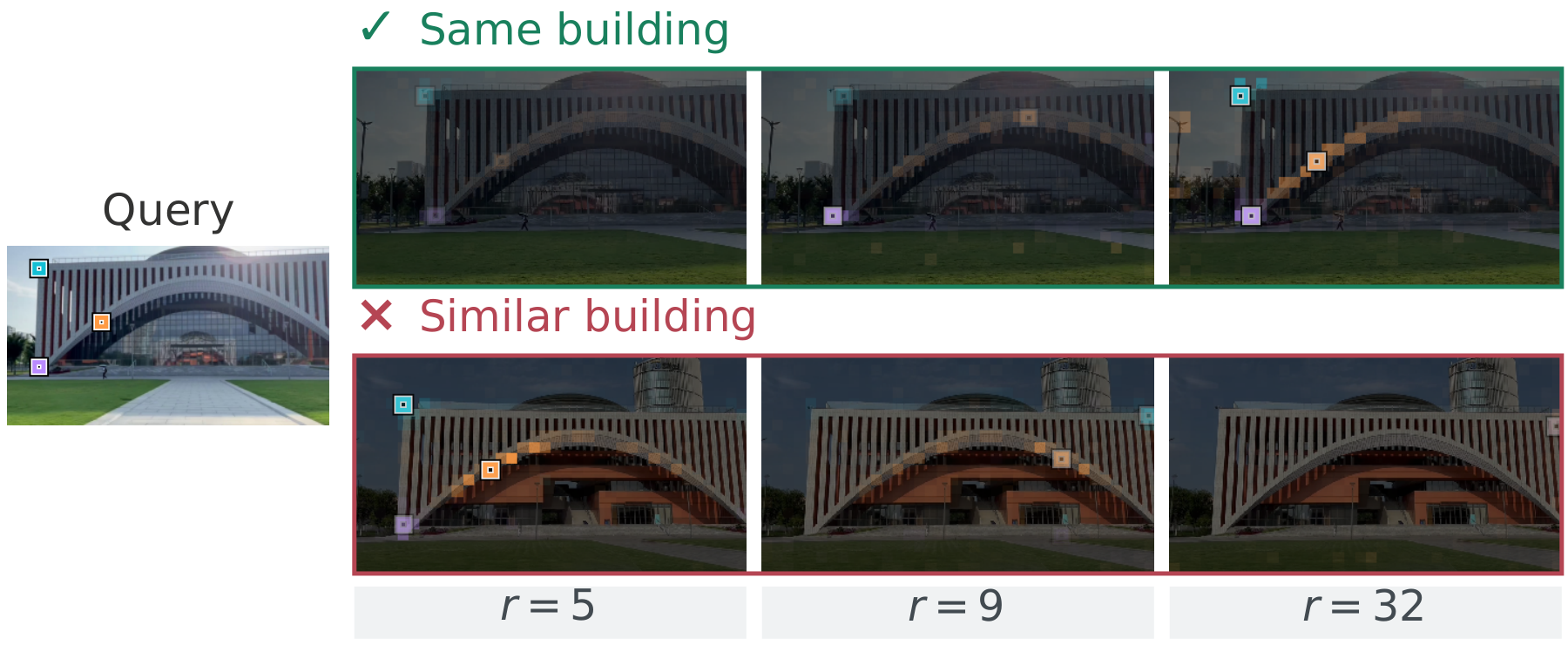}
\caption{\textbf{Cross-view attention evolves across iterations.}
Three fixed queries (colors) shift their responses from a similar building to the same building during one C128/R32 run on 159 views.
Maps average $\beta_r\alpha_r$ over 12 heads, using fixed per-query scales across views and steps; boxes mark peaks.
Checks/crosses denote manually reviewed target identities.}
\label{fig:attention-refinement}
\end{figure}

\begin{figure*}[!t]
\centering
\iflatexml
\includegraphics[width=\linewidth]{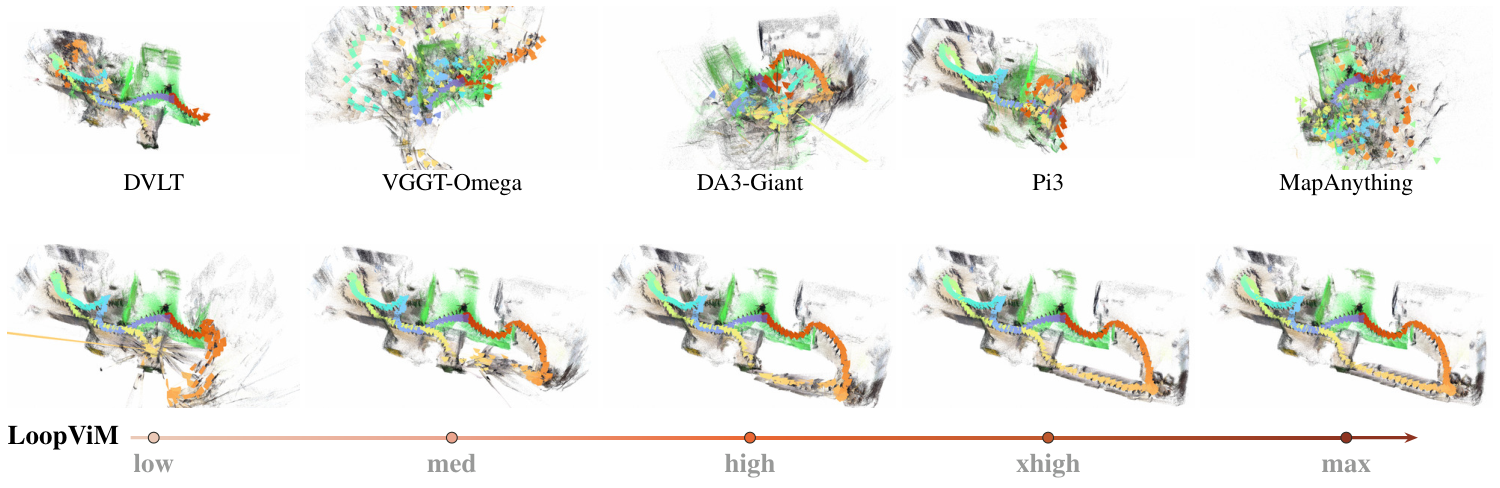}
\else
\setlength{\qualleft}{0pt}
\setlength{\qualnamesep}{16pt}
\setlength{\qualtracksep}{10pt}
\setlength{\qualpresetsep}{4.5pt}
\qualpair{u03}{5}
\par\vspace{-8pt}
\fi
\caption{\textbf{Geometric refinement with increasing reasoning effort.} Five baselines (top) are compared with a low--max \method{} sweep (bottom). Increasing memory capacity from med (C32/R16) to high (C64/R16) separates the returning trajectory and produces a connected layout.\looseness=-1}
\label{fig:qualitative-main}
\end{figure*}

\paragraph{Cross-view associations within a rollout.}
To inspect what changes during recurrence, \cref{fig:attention-refinement} follows three fixed queries through one recurrent run, comparing attention to the same building in another view with attention to a visually similar building. At step 5, all three queries assign more attention mass to the similar building. At step 9, responses remain on both buildings. By step 32, the same-building view receives $5.3$--$6.1\times$ as much mass as the similar-building view. This example shows that cross-view associations can be revised during recurrence as the visual and memory states change the interaction $A_r=\beta_r\alpha_r$.

\paragraph{Geometry across inference budgets.}
\cref{fig:qualitative-teaser,fig:qualitative-main} compare final reconstructions across the low--max presets on two in-the-wild videos. Each scene also includes DVLT R16, VGGT-Omega, DA3-Giant, Pi3, and MapAnything. Within each scene, comparisons share input sampling FPS, viewing camera, overlay settings, and crop.

The examples illustrate different responses to capacity and depth. Among the $R=16$ presets, the circular scene is already coherent at med (C32/R16), while the scene in \cref{fig:qualitative-main} has a separated returning trajectory and connected layout at high (C64/R16). Higher presets further sharpen the circular scene's geometry and reduce noise. The supplementary corridor example (\cref{fig:qualitative-corridor}) illustrates the effect of additional depth at fixed C64: moving from high (R16) to xhigh (R24) separates the displaced return and yields a coherent rectangle, which max retains. In contrast, several baselines fold returning sections or disperse the camera trajectory. Eight additional scenes extend the sweep to ultra=C128/R32 and show both further gains and reversals (\cref{sec:supp-reasoning}), consistent with scene-dependent benefits and saturation at higher budgets.\looseness=-1

\subsection{Runtime and memory costs}
\label{sec:runtime}

We now measure the practical cost of the five inference budgets as input size increases. These resource measurements use the synthetic-input profiling protocol in \cref{sec:setup}; the quality results above cover 2--100 views.

\paragraph{Runtime across input scales.}
\cref{fig:efficiency} shows increasing speedup over DVLT R16 as the input collection grows. For high, the speedup rises from $2.2\times$ at 100 views to $6.8\times$ at 1,000 views. At 1,000 views, low, med, high, xhigh, and max achieve $12.0\times$, $9.5\times$, $6.8\times$, $5.0\times$, and $3.0\times$ speedups, respectively. Absolute runtime and memory curves are in \cref{fig:supp-runtime-memory}, with detailed 1,000-view timings in \cref{tab:profiling}.

\paragraph{Peak GPU-memory usage.}
The runtime reduction also comes with a higher peak allocation. At 1,000 views, high uses 54.6\,GiB versus 47.1\,GiB for DVLT R16, an increase of approximately $15.8\%$ (\cref{tab:profiling}). Across low to max, peak allocation increases from 53.3 to 56.3\,GiB (5.7\%), whereas runtime changes substantially. The allocation includes dense visual states as well as memory tokens: maintaining and updating memory adds state and activation storage despite reducing attention computation.

\paragraph{Cost of additional depth.}
At fixed C64, increasing depth from high (R16) to xhigh (R24) raises the 1,000-view runtime from 45.0 to 61.8\,s, while their recorded peak allocations are identical across the five profiled input sizes (\cref{fig:supp-runtime-memory}). Thus, this depth increase primarily incurs additional runtime in the measured inference setting.

\subsection{Component ablations}
\label{sec:ablations}

We first compare memory-mediated interaction with full attention under a controlled adaptation protocol, then examine the memory update and initialization choices. The variants share a pretrained starting point and matched adaptation budgets; the memory variants are evaluated at C64/R16. This adaptation schedule differs from that of the main model in \cref{tab:quality-results}, accounting for the different Full model scores. Training and evaluation details are given in \cref{sec:supp-ablation-protocol}.

\begin{table}[!htb]
\centering
\captionsetup{position=top,skip=4pt}
\caption{\textbf{Ablation of memory update and initialization.} Variants use a common pretrained starting point and matched adaptation budgets, evaluated at C64/R16. This adaptation schedule differs from that of the main model in \cref{tab:quality-results}; scores should be compared within this table.}
\label{tab:ablation-results}
\label{tab:pending-ablations}
\footnotesize
\setlength{\tabcolsep}{3.2pt}
\renewcommand{\arraystretch}{1.0}
\begingroup
\begin{tabular}{@{}lrrr@{}}
\toprule
\multirow{2}{*}{Variant} & \multicolumn{3}{c}{Quality (\%) $\uparrow$}\\
\cmidrule(l){2-4}
 & \multicolumn{1}{c}{Points Inliers} & \multicolumn{1}{c}{Pose AUC@5} & \multicolumn{1}{c}{Depth Inliers}\\
\midrule
\multicolumn{4}{@{}l}{\textbf{Memory update}}\\
\addlinespace[1pt]
Static memory & 57.4 & 50.3 & 46.4\\
Shared addresses & \underline{62.8} & \underline{58.6} & \underline{51.9}\\
Sequential cross-attention & 58.1 & 51.9 & 47.1\\
\midrule
\multicolumn{4}{@{}l}{\textbf{Memory initialization}}\\
\addlinespace[1pt]
Encoder registers & 57.6 & 50.3 & 46.7\\
Cross-attention readout & 54.2 & 47.0 & 43.6\\
Per-frame average pooling & 62.2 & 57.7 & 51.4\\
Learned queries & 42.6 & 29.8 & 33.2\\
\midrule
\textbf{Full model} & \textbf{64.0} & \textbf{59.8} & \textbf{53.3}\\
\bottomrule
\end{tabular}
\endgroup
\end{table}

\paragraph{Full-attention reference.}
Under the adaptation protocol, memory-mediated interaction retains nearly the same quality as full attention at substantially lower computation. With the same number of training updates as Full model, the full-attention reference achieves 64.3\% point inliers, 60.1\% pose AUC, and 53.5\% depth inliers, exceeding Full model by 0.3, 0.3, and 0.2 percentage points. Full model requires 46 TFLOPs on average over 2--100 views, versus 179 TFLOPs for the reference, which requires approximately $4\times$ as much computation. At 1,000 views, the corresponding costs are 9.8 and 84.2 PFLOPs, widening the computation ratio to approximately $8.6\times$.

\paragraph{Memory update.}
\cref{tab:ablation-results} next isolates persistence and addressing choices. Static memory does not carry updated memory to the next recurrent step; Shared addresses reuses the Gather address for Broadcast; Sequential cross-attention writes memory before reading the updated state. The full model instead uses incoming-memory keys and freshly gathered values. Shared addresses is the closest alternative, with decreases of 1.2, 1.2, and 1.4 percentage points in point inliers, pose AUC, and depth inliers. Static memory and Sequential cross-attention incur larger drops on all three metrics. These comparisons support carrying memory across iterations and retaining separate Gather and Broadcast addresses under the evaluated protocol.

\paragraph{Memory initialization.}
Finally, \cref{tab:ablation-results} compares sampled-feature initialization with four alternatives. Per-frame average pooling uses spatially pooled patch features. The Encoder registers variant encodes additional learned tokens with each image; Cross-attention readout uses learned queries to read patch features. The Learned queries variant instead adds the camera feature after the first local block to a learned query bank, without first reading patch features. Sampled-feature initialization leads all three metrics. Per-frame average pooling is the strongest alternative, followed by Encoder registers and Cross-attention readout; Learned queries gives the lowest scores.

\vspace{3pt}
\section{Discussion and Conclusion}
\label{sec:discussion}

\paragraph{Memory as a recurrent interaction state.}
The controlled full-attention comparison shows that compact memory-mediated exchange can retain nearly the same reconstruction quality at substantially lower computation (\cref{sec:ablations}). The attention visualization illustrates how cross-view associations change within a recurrent rollout (\cref{fig:attention-refinement}), while the improvement over Static memory supports carrying the updated memory state across iterations (\cref{tab:ablation-results}). Together, these findings support using memory as an evolving interface that guides repeated evidence exchange alongside the dense prediction state.

This interpretation also clarifies the scope of the compact bottleneck. For one head at one step, the effective mixing matrix $\boldsymbol{\beta}_r\boldsymbol{\alpha}_r$ has rank at most $L$, restricting that individual exchange. This bound does not characterize the complete network, which also includes residual paths, multiple heads, and MLPs. Moreover, the mixing matrix changes as visual and memory states evolve, allowing successive exchanges to use different interaction patterns.

\paragraph{Conclusion.}
\method{} separates the dense state used for prediction from the compact, evolving working memory used for recurrent global exchange. Training across memory capacities and recurrent depths enables one model to operate at different inference budgets. The reconstruction results establish a new quality--compute frontier, while separate profiling shows substantial runtime reductions with a higher peak GPU-memory cost. These findings support compact persistent working memory as a practical interface for efficient recurrent visual reasoning.

\paragraph{Limitations and future work.}
Our allocation $L=S(C+5)$ uses image count as a practical proxy for growth in scene information, assuming additional views contribute additional information.
It does not measure redundancy or new geometric coverage; estimating this information and adapting memory capacity and depth accordingly remains future work.
We also pair each local update with a global exchange; varying their relative frequency or the capacity used across iterations is another direction for future work. Further discussion of capacity, depth, and generalization is given in \cref{sec:supp-discussion}.

\par\pagebreak

\clearpage
\section*{Acknowledgments}
This work was supported by the National Natural Science Foundation of China (Grant No.~62606405).
Xingyu Chen was supported by the Compute Grant from MiraclePlus and Beijing Haidian Compute Lab and by the Dean's PhD Research Grant from the School of Engineering at Westlake University.
Andreas Geiger was supported by the ERC Starting Grant LEGO-3D (850533) and by the German Research Foundation (DFG) under EXC~2064/1 (project number~390727645).
We thank Yuliang Xiu for helpful discussions and acknowledge the computing support provided by TeleAI and Scalabot.

{\small
\bibliographystyle{loopmem_compact}
\iflatexml

\else
  \bibliography{loopmem}%
\fi}

\clearpage
\appendix
\raggedbottom
\microtypesetup{activate=true}
\clubpenalty=5000
\widowpenalty=10000
\displaywidowpenalty=5000
\makeatletter
\renewcommand\paragraph{\@startsection{paragraph}{4}{\z@}%
  {.65em \@plus .15em \@minus .1em}{-1em}%
  {\normalfont\normalsize\bfseries}}
\makeatother
\setlength{\textfloatsep}{14pt plus 2pt minus 2pt}
\setlength{\dbltextfloatsep}{14pt plus 2pt minus 2pt}
\setlength{\intextsep}{12pt plus 2pt minus 2pt}
\captionsetup[table]{position=top,skip=5pt}
\setcounter{dbltopnumber}{1}
\setcounter{page}{1}
\renewcommand{\thepage}{S\arabic{page}}
\widepanel{
\panellayout{\begin{minipage}{\textwidth}}{\begin{figure}}
\centering
{\Large\textbf{\thetitle}\\
\vspace{0.5em}Supplementary Material\par}
\vspace{1.0em}
\centering
\captionsetup{hypcap=false}
\papergraphic[width=\textwidth]{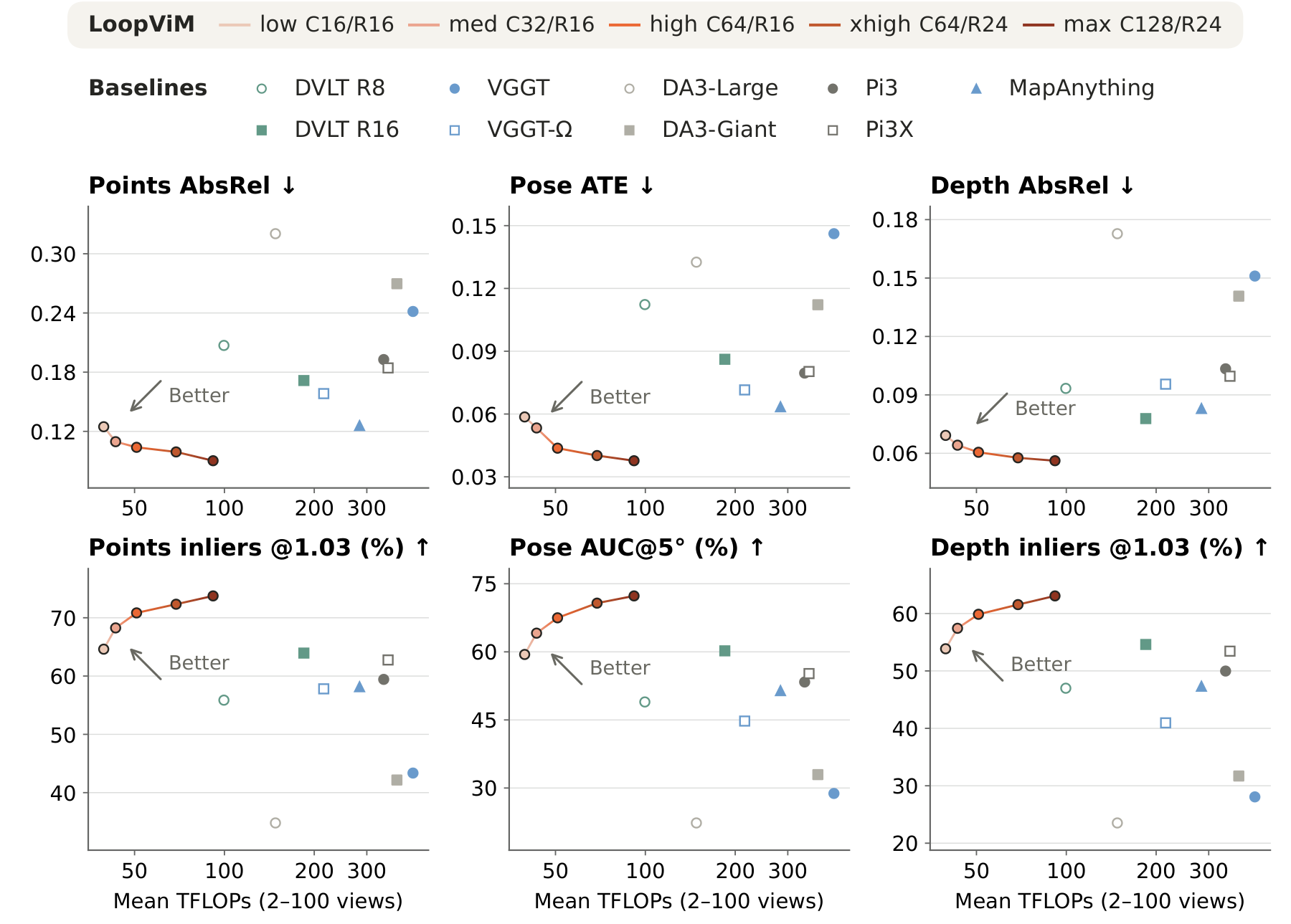}
\panelcaption{figure}{\textbf{Six-metric quality--computation tradeoffs.}
Five reasoning effort presets and nine baseline configurations are evaluated across the eight view counts from 2 to 100.
The presets change inference capacity and depth while sharing model weights.
FLOPs are architecture operation counts.}
\label{fig:supp-compute-quality}
\panellayout{\end{minipage}}{\end{figure}}
\vspace{1.0em}
}

\begin{figure*}[!t]
\centering
\papergraphic[width=\textwidth]{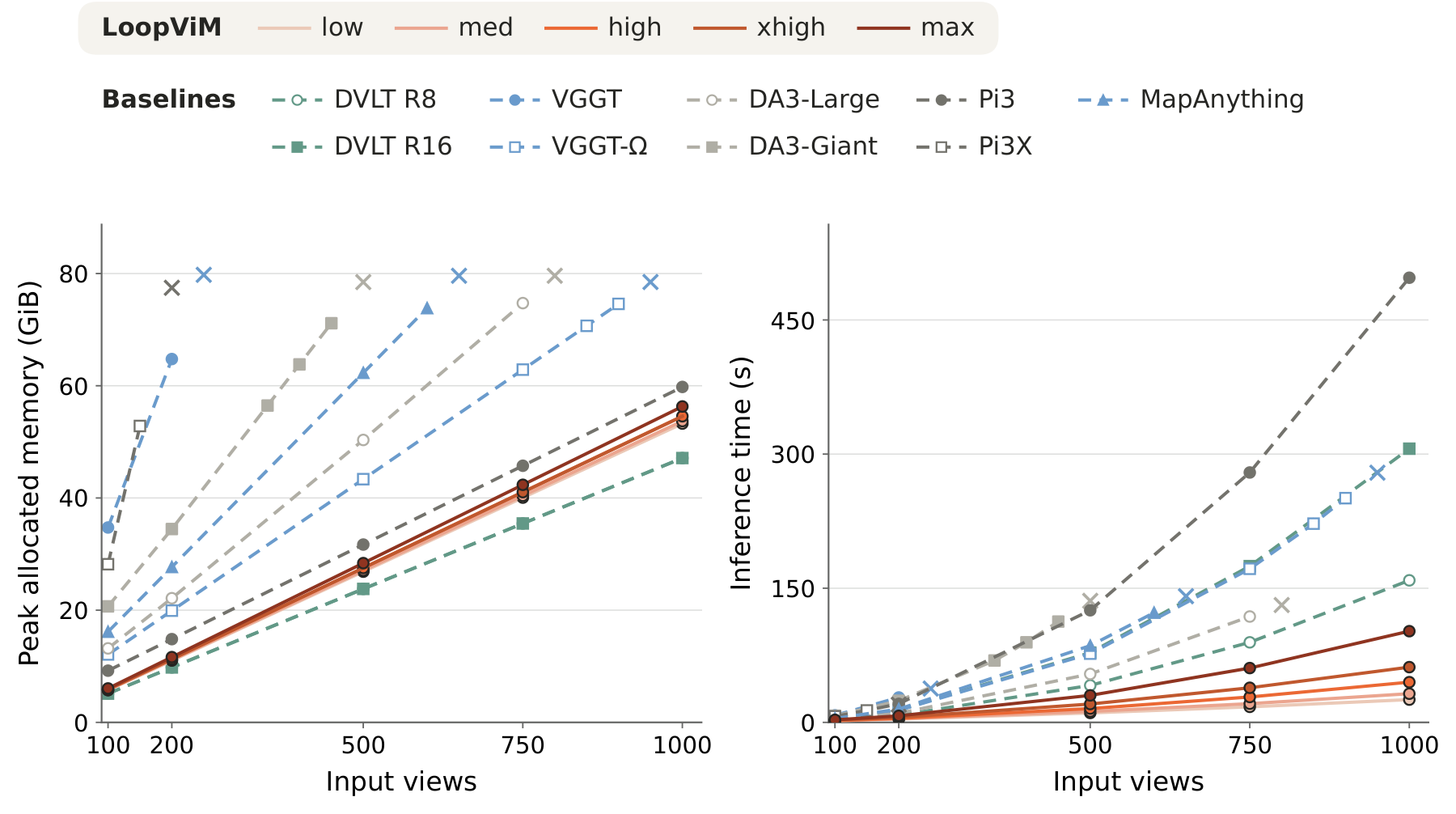}
\caption{\textbf{Runtime and GPU-memory costs of the five presets.}
At 1,000 views, high (C64/R16) takes 45.0\,s, giving a $6.8\times$ speedup over DVLT $R=16$ with approximately $15.8\%$ more peak allocated memory.
Crosses mark the first tested view count at which a run failed. Their vertical positions are extrapolated for display.
}
\label{fig:supp-runtime-memory}
\end{figure*}

\section{\texorpdfstring{\raggedright Benchmark Curves and\\Reasoning Effort Presets}{Benchmark Curves and Reasoning Effort Presets}}
\label{sec:supp-results}

\cref{tab:quality-results} reports the three component metrics of the main paper's mean task score, together with counted computation. Parameter counts are reported in \cref{sec:supp-resources}. Plot labels VGGT-$\Omega$, DA3-G/L, and MapA denote VGGT-Omega, DA3-Giant/Large, and MapAnything, respectively.
\cref{fig:supp-compute-quality,fig:supp-capacity-depth} retain all six quality metrics for the preset and capacity--depth comparisons, respectively.
The med, high, xhigh and max presets improve all six aggregate metrics over the nine baseline configurations. The low preset improves four of six means over DVLT R16, but has lower pose AUC and depth inlier rate.
C32/R16 exceeds C16/R32 on five of six mean metrics, whereas C64/R24 exceeds C128/R16 on five. The max preset reduces point AbsRel relative to xhigh by 9.0\% on average and 31.0\% at 100 views (\cref{fig:supp-compute-quality,fig:supp-capacity-depth,fig:supp-benchmark}). Both $R=8\rightarrow16$ and $R=16\rightarrow24$ improve every metric at every capacity; $R=24\rightarrow32$ improves only two of six metrics at C32 and C64, and one at C128.
\cref{fig:supp-benchmark} retains all eight measured view counts for five \method{} presets and nine baseline configurations.
Each plotted point equally averages ETH3D, ScanNet++, and TartanAirV2-WB.
The aggregate table then equally averages the eight view counts.

\subsection{\texorpdfstring{Selecting Representative Presets}{Selecting Representative Presets}}
\label{sec:supp-operating-points}

We select five representative presets through multi-metric Pareto analysis of the full $4\times4$ capacity--depth grid.
The analysis uses the six benchmark metrics on the three datasets shown in \cref{fig:supp-preset-selection}, together with the counted computation for 1,000 input views.
For each quality metric, the desired direction follows its definition: minimize the three errors and maximize the two inlier rates and pose AUC.
A configuration is jointly dominated if another requires no more counted computation and is no worse on all six quality metrics, with at least one strict improvement.
All five selected presets are jointly non-dominated and span different computation levels.
They are representative choices from the non-dominated set.

Selection uses the plotted benchmark results.
We use 1,000-view architecture counts to expose the long-sequence computation differences between capacities and depths; the accompanying quality values remain averages over 2--100 views.
\cref{tab:effort-presets} identifies the selected settings, and \cref{fig:compute-quality} reports their mean computation over the eight quality-evaluation view counts.

\newpage %
\panellayout{\noindent\begin{minipage}{\columnwidth}}{\begin{table}}
\captionsetup{hypcap=false}
\panelcaption{table}{\textbf{Five reasoning effort presets of one fixed-weight model.}
The table maps the selected points in \cref{fig:supp-preset-selection} to their names.
}
\label{tab:effort-presets}
\centering\small
\begin{tabular*}{\linewidth}{@{\extracolsep{\fill}}lrrr@{}}
\toprule
Reasoning effort & $C$ & $R$ & 1,000-view PFLOPs\\
\midrule
low   & 16  & 16 & 3.86\\
med   & 32  & 16 & 5.91\\
high  & 64  & 16 & 10.01\\
xhigh & 64  & 24 & 14.76\\
max   & 128 & 24 & 27.06\\
\bottomrule
\end{tabular*}
\panellayout{\end{minipage}}{\end{table}}

\widepanel{
\panellayout{\begin{minipage}{\textwidth}}{\begin{figure}}
\captionsetup{hypcap=false}
\centering
\papergraphic[width=\textwidth]{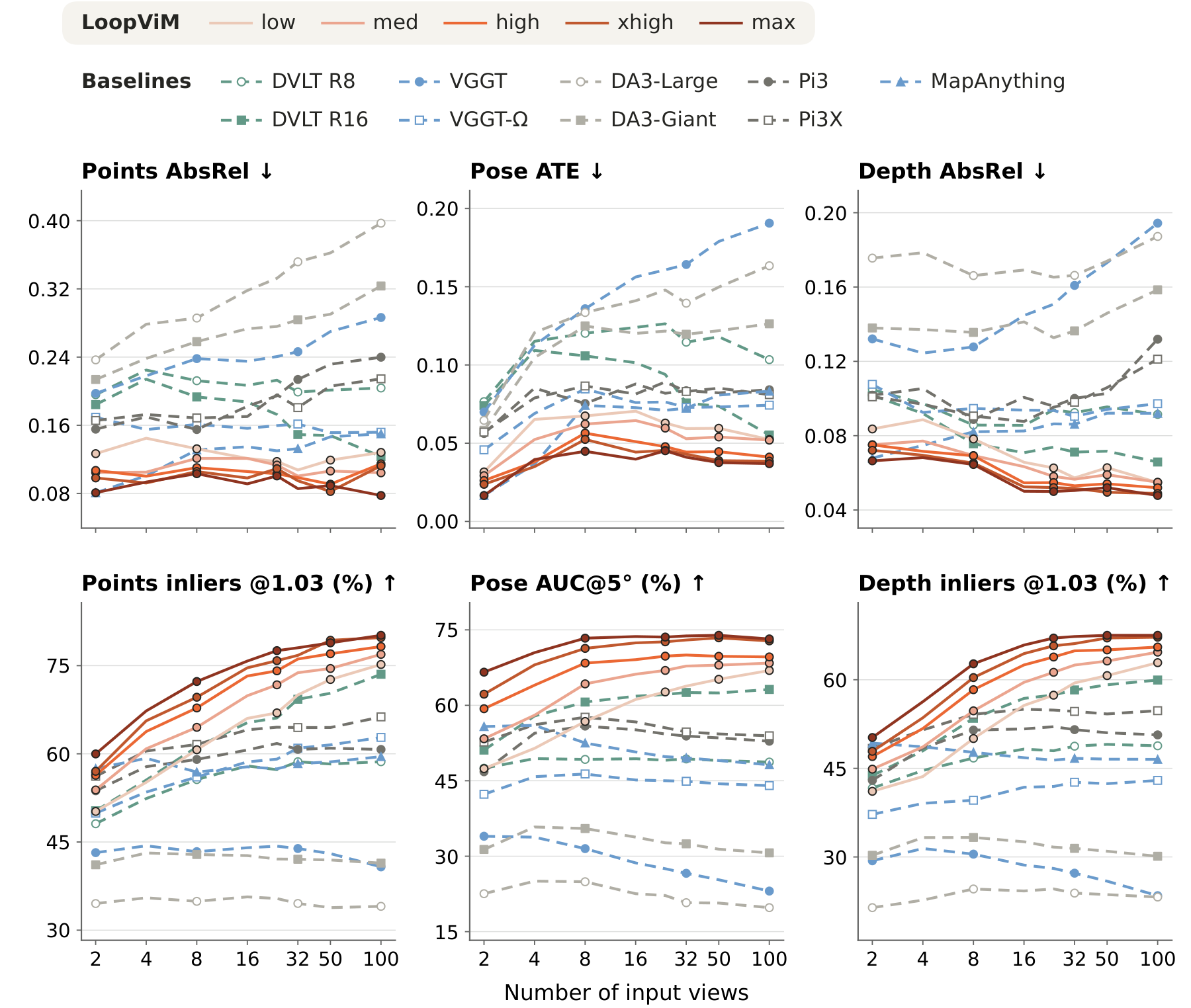}
\panelcaption{figure}{\textbf{Dense reconstruction across view counts.}
Six metrics for five \method{} presets (solid) and nine baseline configurations (dashed) across eight view counts.
}
\label{fig:supp-benchmark}
\panellayout{\end{minipage}}{\end{figure}}
\vspace{1em}
}

\subsection{\texorpdfstring{Runtime and Memory Measurements}{Runtime and Memory Measurements}}
\label{sec:supp-runtime}

\cref{fig:supp-runtime-memory} reports complete-wrapper runtime and peak allocated memory, with detailed 1,000-view measurements in \cref{tab:profiling}.
The low, med, and high presets use $R=16$, while xhigh and max use $R=24$. \cref{fig:supp-runtime-memory} shows DVLT at $R=8$ and $R=16$, and \cref{fig:efficiency} in the main paper reports speedups relative to DVLT R16 at the same view count.
Together with the quality and counted-computation results, they characterize the available inference controls.

\newpage
\cref{tab:resource-brackets} reports the largest successful formal measurement and the first observed resource failure for each configuration.
The search records out-of-memory or indexing-limit failures as resource boundaries.
The plotted failure marker's horizontal location is measured; its vertical position is extrapolated for display.

\onecolumn
\vspace*{\fill}
\panellayout{\noindent\begin{minipage}{\textwidth}}{}
\captionsetup{hypcap=false}
\panellayout{\begin{minipage}{\linewidth}}{\begin{figure}}
\centering
\papergraphic[width=\textwidth]{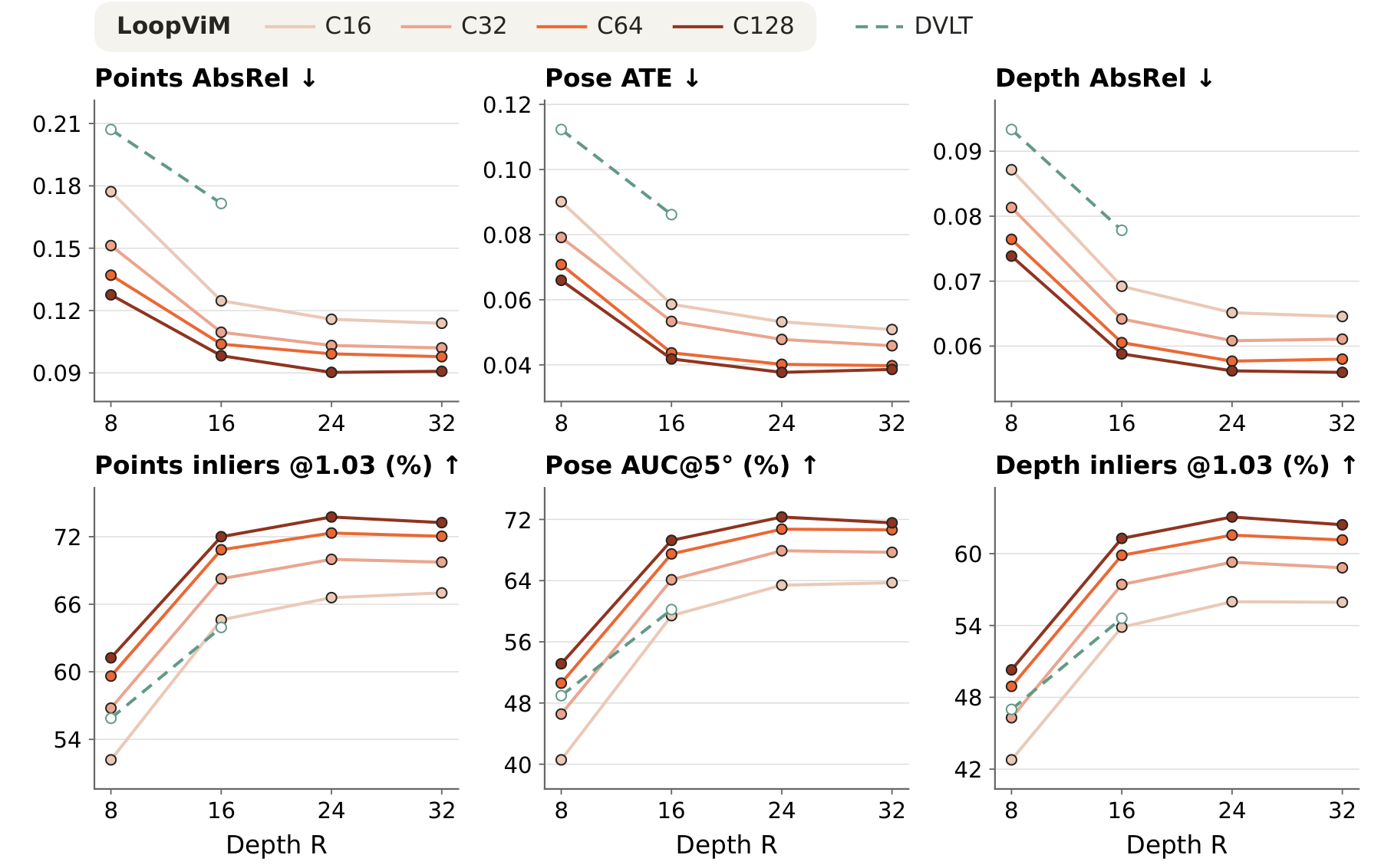}
\panelcaption{figure}{\looseness=-1\relax\textbf{Capacity and depth across all six quality metrics.}
All 16 \method{} settings share model weights.
Increasing $R$ from 8 to 24 improves all six means at every capacity; further iterations have metric-dependent benefits and reversals.
DVLT is evaluated at $R=8$ and $16$.}
\label{fig:supp-capacity-depth}
\panellayout{\end{minipage}}{\end{figure}}\par\vspace{12pt}\noindent
\panellayout{\begin{minipage}[t]{\dimexpr(\textwidth-\columnsep)/2\relax}}{\begin{table}}
\vspace{0pt}
\panelcaption{table}{\textbf{Runtime and peak allocated GPU memory at 1,000 views.}
Speedup is relative to DVLT at $R=16$.}
\label{tab:profiling}
\centering
\small
\begin{tabular*}{\linewidth}{@{\extracolsep{\fill}}lrrrr@{}}
\toprule
& Mean & SD & & Peak\\
Configuration & (s) & (s) & Speedup & (GiB)\\
\midrule
DVLT ($R=16$) & 306.06 & 0.49 & $1.00\times$ & 47.1\\
\midrule
low (C16/R16) & 25.49 & 0.82 & $12.01\times$ & 53.3\\
med (C32/R16) & 32.11 & 0.27 & $9.53\times$ & 53.7\\
high (C64/R16) & 44.99 & 0.27 & $6.80\times$ & 54.6\\
xhigh (C64/R24) & 61.79 & 0.26 & $4.95\times$ & 54.6\\
max (C128/R24) & 102.01 & 0.25 & $3.00\times$ & 56.3\\
\bottomrule
\end{tabular*}
\panellayout{\end{minipage}}{\end{table}}\hfill
\panellayout{\begin{minipage}[t]{\dimexpr(\textwidth-\columnsep)/2\relax}}{\begin{table}}
\vspace{0pt}
\panelcaption{table}{\textbf{Observed resource-test brackets in input views.}
Both endpoints are observed, with a 50-view interval for every configuration.
}
\label{tab:resource-brackets}
\centering\small
\renewcommand{\arraystretch}{0.9}
\begin{tabular*}{\linewidth}{@{\extracolsep{\fill}}lrr@{}}
\toprule
Configuration & Last success & First failure\\
\midrule
MapAnything & 600 & 650\\
Pi3X & 150 & 200\\
Pi3 & 1300 & 1350\\
DA3-Large & 750 & 800\\
DA3-Giant & 450 & 500\\
VGGT & 200 & 250\\
VGGT-Omega & 900 & 950\\
DVLT R8 & 1650 & 1700\\
DVLT R16 & 1650 & 1700\\
low (C16/R16) & 1450 & 1500\\
med (C32/R16) & 1450 & 1500\\
high (C64/R16) & 1400 & 1450\\
xhigh (C64/R24) & 1400 & 1450\\
max (C128/R24) & 1350 & 1400\\
\bottomrule
\end{tabular*}
\panellayout{\end{minipage}}{\end{table}}
\panellayout{\end{minipage}}{}\par\vspace*{\fill}

\widepanel{
\panellayout{\begin{minipage}{\textwidth}}{\begin{figure}}
\captionsetup{hypcap=false}
\centering
\papergraphic[width=\textwidth]{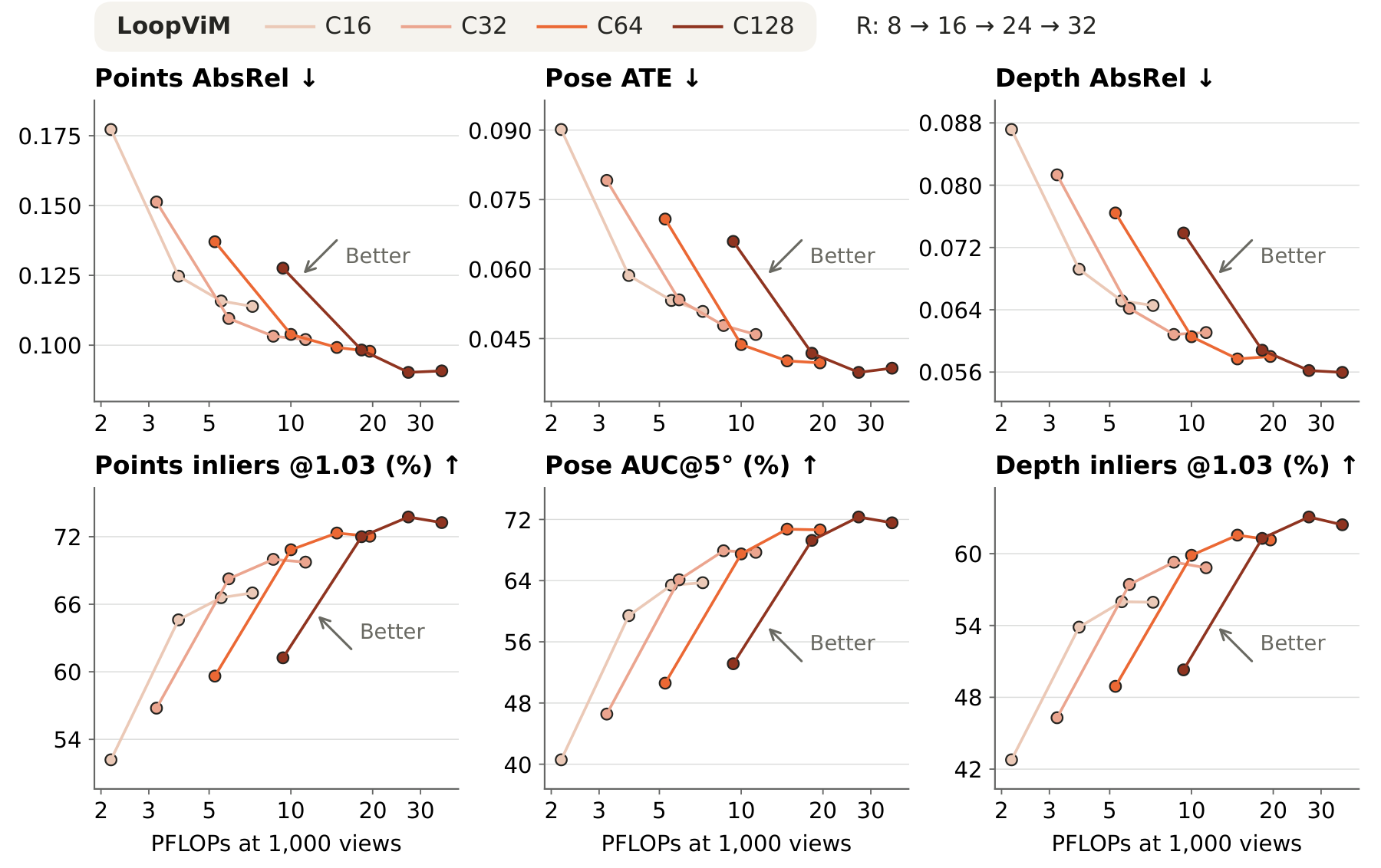}
\panelcaption{figure}{\textbf{Full capacity--depth grid used to select reasoning effort presets.}
The horizontal axis shows counted PFLOPs at 1,000 views on a log scale. Quality is averaged over 2--100 views.
Each panel displays one quality objective for all 16 configurations. Five representative points are selected through joint multi-metric Pareto analysis and listed in \cref{tab:effort-presets}.
}
\label{fig:supp-preset-selection}
\panellayout{\end{minipage}}{\end{figure}}
\vspace{1em}
}
\section{Notation and Complete Forward Pass}
\label{sec:supp-algorithm}

\cref{tab:notation,alg:forward} specify the state dimensions and the order of operations used by the reconstruction instance.
The memory is initialized once, immediately after the first local block.
Both memory addresses for an iteration are computed from its incoming state.
The output projection and residual/MLP shell then update the visual and memory branches together.

\Needspace{6\baselineskip}
\subsection{Complete attention and state update}
\label{sec:supp-joint-update}
For head $h$ of width $d_h$, let $q_h$ and $k_h$ include their respective head-wise Q/K normalization. The projections are shared across visual and memory tokens:
\begin{equation}
\begin{aligned}
Q_X^h&=q_h(\LN(\overline{\vx}_r)), &K_X^h&=k_h(\LN(\overline{\vx}_r)),\\
V_X^h&=v_h(\LN(\overline{\vx}_r)), &Q_M^h&=q_h(\LN(\vm_{r-1})),\\
&&K_M^h&=k_h(\LN(\vm_{r-1})).
\end{aligned}
\label{eq:attention-projections}
\end{equation}
The value projection acts on dense tokens, from which current evidence is gathered. Both memory addresses are computed from $\vm_{r-1}$ before either state is updated; Broadcast uses the newly gathered values.
With head indices and attention scaling written explicitly, Gather and Broadcast are
\begin{align}
\alpha_r^h&=\smax\!\left(\frac{Q_M^h(K_X^h)^\top}{\sqrt{d_h}}\right),
&G_r^h&=\alpha_r^h V_X^h,\label{eq:supp-gather}\\
\beta_r^h&=\smax\!\left(\frac{Q_X^h(K_M^h)^\top}{\sqrt{d_h}}\right),
&B_r^h&=\beta_r^h G_r^h.\label{eq:supp-broadcast}
\end{align}
Softmax acts row-wise; $G_r^h\in\mathbb R^{L\times d_h}$ and $B_r^h\in\mathbb R^{N\times d_h}$.
The induced global interaction for this head is $A_r^h=\beta_r^h\alpha_r^h$.
The main-text shorthand suppresses $h$ and uses $Q_X=Q_X^h/\sqrt{d_h}$ and $Q_M=Q_M^h/\sqrt{d_h}$, with keys and values unchanged.
\begingroup
For $H$ heads with $d=Hd_h$, concatenate the outputs of \cref{eq:supp-gather,eq:supp-broadcast} along the channel axis:
\begin{equation}
\begin{aligned}
\mathbf G_r&=\operatorname{Concat}_{h=1}^{H}G_r^h\in\mathbb R^{L\times d},\\
\mathbf B_r&=\operatorname{Concat}_{h=1}^{H}B_r^h\in\mathbb R^{N\times d}.
\end{aligned}
\label{eq:head-concatenation}
\end{equation}
\Needspace{6\baselineskip}
The same output projection is applied to the visual and memory branches. Concatenation below is along the \mbox{token axis:}
\begin{equation}
\begin{aligned}
\mathbf Z_r&=\concat(\overline{\vx}_r,\vm_{r-1}),\\
\boldsymbol\Delta_r&=\concat(\mathbf B_r,\mathbf G_r)W_O+\mathbf b_O.
\end{aligned}
\label{eq:transformer-branches}
\end{equation}
The shared global Transformer block updates both states as
{\small
\begin{equation}
\begin{aligned}
\mathbf H_r&=\mathbf Z_r+s_{\mathrm{attn}}(\tau_r)\odot\operatorname{LS}_1(\boldsymbol\Delta_r),\\
\mathbf T_r&=\mathbf H_r+s_{\mathrm{mlp}}(\tau_r)\odot\operatorname{LS}_2\big(\MLP(\LN(\mathbf H_r))\big),\\
\concat(\vx_r,\vm_r)&=s_{\mathrm{out}}(\tau_r)\odot\mathbf T_r.
\end{aligned}
\label{eq:conditioned-transformer-update}
\end{equation}}
Here $\operatorname{LS}_1,\operatorname{LS}_2$ are channel-wise LayerScale operations; $\odot$ denotes channel-wise scaling broadcast over tokens. Biases are included in the projections and MLP. Training-time dropout and stochastic-depth operators are suppressed in this inference-level notation.
Normalization, output projection, MLP and conditioning parameters are shared across visual and memory tokens in this block.

The local and global blocks are conditioned on a rollout interval $\tau_r$. The schedule is inherited from the recurrent backbone. For the evaluated $R>1$, let
\begin{equation}
t_r=\frac{r-1}{R-1},\qquad
\tau_r=\begin{cases}(t_r,t_{r+1}),&r<R,\\(1,1),&r=R.\end{cases}
\label{eq:iteration-conditioning}
\end{equation}
A sinusoidal encoding and MLP map $\tau_r$ to the attention-residual, MLP-residual and output scales. The local and global blocks have distinct parameters, each shared over iterations, and each receives the same interval for a given step. The local block applies its update independently to each view and retains 2D rotary positional information. Changing $R$ changes both the number of steps and their \mbox{conditioning schedule}.
\looseness=-1
\endgroup

\subsection{Forward algorithm and reconstruction heads}

\begin{algorithm}[t]
\small
\caption{\method{} reconstruction forward pass}
\label{alg:forward}
\begingroup
\iflatexml
  \makeatletter\let\ALG@step\webalgorithmstep\makeatother
\fi
\begin{algorithmic}[1]
\Require Images $\{I_s\}_{s=1}^{S}$, capacity $C$, recurrent depth $R>1$
\State Encode images once with the visual encoder
\State Attach one camera and four register tokens per view
\State Form $\vx_0\in\mathbb{R}^{S(P+5)\times d}$
\State Set $t_j=(j-1)/(R-1)$ for $j=1,\ldots,R$
\For{$r=1,\ldots,R$}
  \State $\tau_r\gets(t_r,t_{r+1})$ if $r<R$, else $(1,1)$
  \State $\overline{\vx}_r\gets\mathcal{L}_{\theta_{\rm loc}}(\vx_{r-1};\tau_r)$
  \If{$r=1$}
    \State Sample $SC$ patch features from $\overline{\vx}_{1,\rm patch}$ across all views without replacement
    \State Concatenate the sampled features with the $5S$ camera and register features to form $\vm_0$, \cref{eq:memory-initialization}
  \EndIf
  \State Normalize $\overline{\vx}_r$ and $\vm_{r-1}$
  \State Project per-head $Q_X^h,K_X^h,V_X^h,Q_M^h,K_M^h$
  \State Apply head-wise Q/K normalization, \cref{eq:attention-projections}
  \State Gather $G_r^h$ using \cref{eq:supp-gather}
  \State Broadcast $B_r^h$ using \cref{eq:supp-broadcast}
  \State Concatenate heads; apply $W_O,\mathbf b_O$, \cref{eq:transformer-branches}
  \State Apply the shared residual/MLP shell, \cref{eq:conditioned-transformer-update}
  \State Split its output into $\vx_r$ and $\vm_r$
\EndFor
\State Decode rays, depth, confidence, and pose features from $\vx_R$
\State Form world points from rays/depth; fit evaluated poses from rays
\State \Return Geometric predictions
\end{algorithmic}
\endgroup
\end{algorithm}

\paragraph{Feature encoding and local processing.}
The ViT-B/14 encoder has 12 layers, width 768, and 12 heads.
It is initialized with DINOv2 weights and fine-tuned for reconstruction.
Its normalized patch features initialize the visual patch state.
The camera and register tokens are supplied by the reconstruction model; they are not the DINO classification/register outputs.
The local block applies view-wise self-attention with 2D rotary positional information, followed by its residual/MLP operations.
The global block uses the Gather/Broadcast interaction described in the main paper.

\paragraph{Output heads.}
Ray and depth decoders each map width 768 to width 384 and use two transformer blocks with six heads before output prediction.
The reconstruction model uses a progressive depth upsampling head with spatial convolution.
The auxiliary camera head predicts a nine-dimensional pose encoding from ray-decoder camera features.
For evaluation, camera poses and intrinsics are fitted from predicted rays, and pointmaps are constructed from rays and depth (\cref{sec:supp-eval}).

\begin{figure*}[t]
\centering
\papergraphic[width=\textwidth]{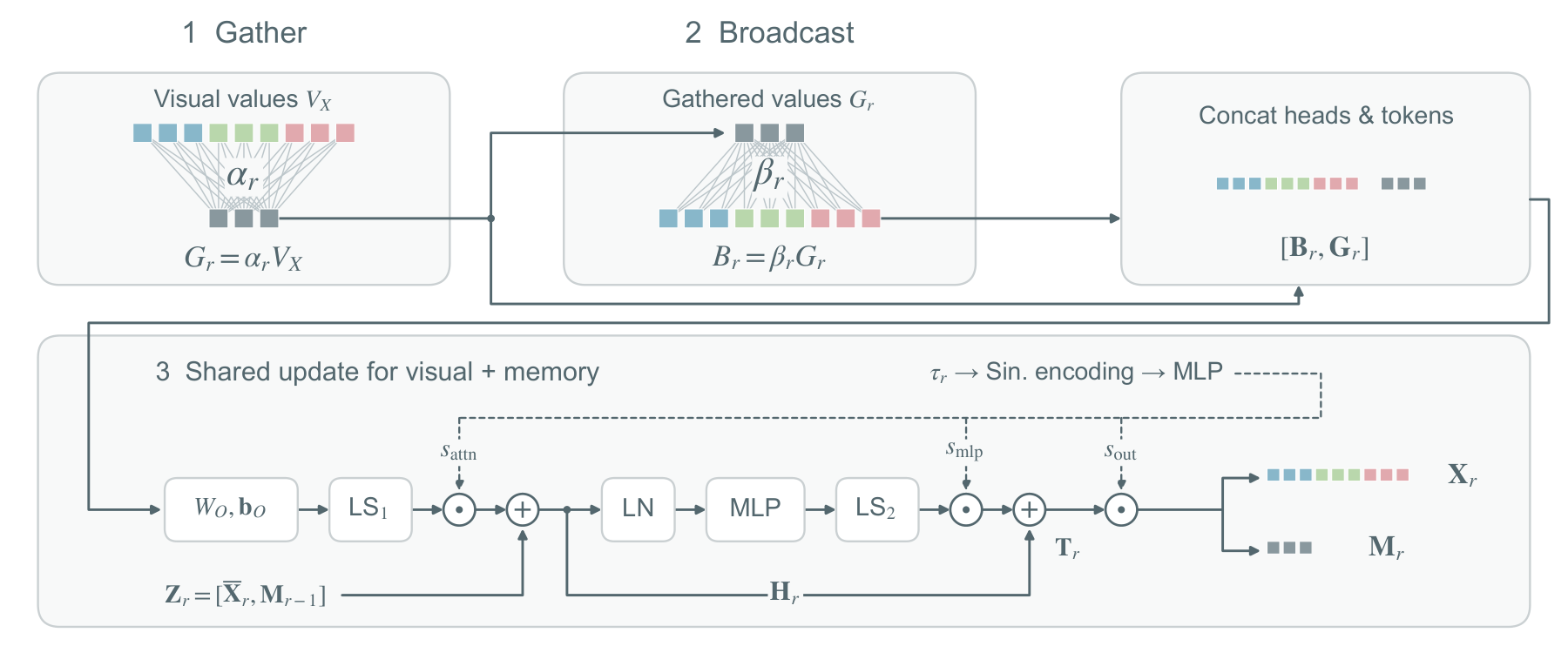}
\caption{\spaceskip=.24em plus .12em minus .10em\relax\looseness=-1\relax\textbf{Information and residual paths within one global update.}
Head indices are suppressed in the interaction labels.
 Both memory addresses are projected from the incoming memory.
The Gather result supplies the Broadcast values and the memory output branch.
Visual and memory residuals retain their respective incoming states before the shared MLP and output scaling.
No decoder reads the final memory directly.}
\label{fig:supp-flow}
\end{figure*}

\section{\texorpdfstring{\raggedright Capacity, Symmetry, and\\Computational Accounting}{Capacity, Symmetry, and Computational Accounting}}
\label{sec:supp-cost}

\paragraph{Capacity selection versus feature selection.}
The random draw selecting $C$ determines the number of memory tokens.
The random sample selecting patch features determines their initial content.
The selected capacity is synchronized across workers; patch selection additionally depends on the worker and training step.
For a given rollout, the initial selection is retained and the memory then evolves by learned updates.
The default inference setting uses $C=64$, $R=16$, and sampling seed zero.
The memory is a within-forward state; it is not a cache accumulated across independent calls.

\begin{table}[ht]
\caption{Notation. Batch dimensions are suppressed. The evaluated hidden width is $d=768$ with 12 attention heads. The main text suppresses the head index; its queries include attention scaling.}
\label{tab:notation}
\centering\small
\begingroup
\begin{tabularx}{\columnwidth}{@{}lX@{}}
\toprule
Symbol & Meaning\\
\midrule
$S,P$ & Number of views and patch tokens per view\\
$d,d_h,H$ & Hidden width, head width, and head count ($d=Hd_h$)\\
$N=S(P+5)$ & Visual token count (including specials)\\
$C$ & Memory capacity: per-view-equivalent patch-token budget\\
$L=S(C+5)$ & Total memory size: token count including special tokens\\
$R,r$ & Recurrent depth and current iteration\\
$\vx_r,\vm_r$ & Dense visual and memory states after iteration $r$\\
$\overline{\vx}_r$ & Visual state after the local block\\
$\operatorname{Init}_{L}$ & Task-specific feature selection initializing $L$ memory tokens from $\overline{\vx}_1$\\
$G_r^h,B_r^h$ & Per-head Gather and Broadcast messages\\
$\mathbf G_r,\mathbf B_r$ & Messages after head concatenation\\
$\alpha_r^h,\beta_r^h$ & Row-normalized Gather and Broadcast weights\\
$A_r^h$ & Global interaction $\beta_r^h\alpha_r^h$ for one head and step\\
$\tau_r$ & Interval conditioning for iteration $r$\\
\bottomrule
\end{tabularx}
\endgroup

\end{table}

\paragraph{Memory-token ordering.}
For one attention head (suppressing its index) and a fixed dense state, permuting memory tokens by a permutation matrix $\mathbf{\Pi}$ gives
\begin{equation}
 \alpha'_r=\mathbf{\Pi}\alpha_r,\quad
 \beta'_r=\beta_r\mathbf{\Pi}^{\top},\quad
 G'_r=\mathbf{\Pi}G_r,\quad
 B'_r=B_r.
\end{equation}
Shared token-wise normalization, projections, residual operations, and MLPs preserve this equivariance.
Thus the global core does not depend on an arbitrary ordering of the memory tokens.

\paragraph{Length flexibility.}
The attention and shared token-wise shell accept different positive memory lengths.
We use $L=S(C+5)$ in our experiments.

\Needspace{9\baselineskip}
\paragraph{Full cost decomposition.}
Let $T_{\rm enc}$ and $T_{\rm dec}$ denote encoder and decoder/postprocessing costs.
A schematic \mbox{total is}
\begin{equation}
\begin{split}
T_{\rm full} &\sim T_{\rm enc}+T_{\rm dec}\\
 &\quad+R(T_{\rm local}+T_{\rm global,full}+T_{\rm dense}),\\
T_{\rm mem} &\sim T_{\rm enc}+T_{\rm dec}\\
 &\quad+R(T_{\rm local}+T_{\rm global,mem}\\
 &\hspace{35mm}+T_{\rm dense}+T_{\rm slots}).
\end{split}
\label{eq:supp-total}
\end{equation}
These terms describe encoder, decoder, local, global, dense-token, and memory-token computation.
The local attention pair term is $O(S(P+5)^2d)$.
Dense token-wise projections and MLPs remain, and memory processing adds analogous operations on $L$ tokens.

\paragraph{Single-step bottleneck.}
For one head (suppressing its index), $A_r=\beta_r\alpha_r$ is an $N\times N$ matrix factored through $L$ memory tokens, with rank bounded by $\min(N,L)$.
This is a per-head, per-step mixing bound.
Increasing capacity can relax this per-step bottleneck.

\Needspace{6\baselineskip}
\begin{samepage}
\section{Implementation Details}
\label{sec:supp-protocol}

\paragraph{Initialization and stage transitions.}
Stage 1 initializes the ViT-B/14 encoder from DINOv2 and trains the full reconstruction model with a Linear depth output.
Stage 2 loads Stage 1 weights and extends depth exposure to the four discrete inference depths.
Stage 3 loads Stage 2 weights, replaces the Linear depth output with newly initialized convolutional output layers, and trains the entire depth decoder, including its retained projection and transformer blocks.
The encoder, recurrent core, ray decoder, and camera head are frozen in Stage 3.
Stage 4 loads Stage 3 weights and fine-tunes the full model with the trained Conv output.
Each transition initializes a new optimizer and learning-rate schedule.
All 16 inference configurations use the same final weights.
\end{samepage}

\begin{table*}[t]
\caption{\textbf{Four-stage training schedule.}
All stages use 32 GPUs.
Image and token budgets are per-GPU packing caps; the packed batch varies with view count and aspect ratio.
The four stages comprise 600k optimizer updates in total.}
\label{tab:training-stages}
\label{tab:training}
\centering\small
\setlength{\tabcolsep}{5pt}
\begin{tabular}{@{}clrrrrrl@{}}
\toprule
Stage & Trainable parameters / depth output & Steps & Peak LR & Warmup & Images/GPU & Tokens/GPU & Depth $R$\\
\midrule
1 & Full model / Linear & 200k & $3\!\times\!10^{-4}$ & 0 & 288 & 135,360 & Integers 8--16\\
2 & Full model / Linear & 200k & $10^{-5}$ & 5,000 & 288 & 110,000 & 8, 16, 24, 32\\
3 & Entire depth decoder / Conv & 100k & $10^{-4}$ & 500 & 36 & 20,736 & 8, 16, 24, 32\\
4 & Full model / Conv & 100k & $10^{-6}$ & 2,000 & 108 & 62,208 & 8, 16, 24, 32\\
\bottomrule
\end{tabular}

\end{table*}

\paragraph{Optimization.}
We use AdamW with $(\beta_1,\beta_2)=(0.9,0.999)$, $\epsilon=10^{-8}$, weight decay 0.05, and gradient-norm clipping at 1.0.
Each stage uses its warmup in \cref{tab:training-stages}, followed by cosine decay to 0.01 times the peak learning rate.
The encoder learning rate is multiplied by 0.1 in Stages 1, 2, and 4.
Training uses seed 42, BF16 mixed precision, one update per packed batch, and gradient checkpointing except in Stage 3.
The per-GPU token accounting adds 160 tokens per image in Stages 1 and 2 and zero in Stages 3 and 4.
Initial memory feature sampling depends on training step and worker rank.

\paragraph{Capacity and depth sampling.}
\label{sec:supp-training-sampling}
All four stages sample capacities $C\in\{16,32,64,128\}$.
Stage 1 samples integer depths by $R=\operatorname{round}(8+8u)$, $u\sim\operatorname{Beta}(2,1)$.
Stages 2--4 sample $R\in\{8,16,24,32\}$.
For each discrete control, an independent draw $u\sim\operatorname{Beta}(2,1)$ selects candidate index $j=\operatorname{round}(3u)$.
Capacity and depth choices are synchronized across distributed workers.
The resulting candidate probabilities are
\begin{equation}
\left(\frac{1}{36},\frac{8}{36},\frac{16}{36},\frac{11}{36}\right).
\end{equation}
The computation varies jointly with capacity, input size, and iteration count.

\paragraph{Final-state supervision.}
All objectives read predictions from the final recurrent state.
Stages 1, 2, and 4 optimize
\begin{equation}
 \mathcal{L}=
 \mathcal{L}_{\mathrm{point}}+
 \mathcal{L}_{\mathrm{depth}}+
 \mathcal{L}_{\mathrm{ray}}+
 \mathcal{L}_{\mathrm{camera}}.
 \label{eq:loss}
\end{equation}
Stage 3 trains the entire depth decoder with only the point and depth terms; the remaining modules are frozen.
Every enabled top-level term has unit weight.
In the full-model stages, gradients from the final prediction pass through the unrolled computation to train the recurrent updater.
Point supervision averages Euclidean point residuals over valid pixels without confidence weighting.
Depth supervision uses absolute residuals and a four-scale edge term on synthetic data.
Stages 1 and 2 disable depth confidence weighting; Stages 3 and 4 use the per-pixel term $c|\hat z-z|-0.2\log c$, retaining the lower 98\% of valid confidence-weighted losses before averaging.
The depth edge term uses scales with strides 1, 2, 4, and 8 and is not confidence weighted.
Prediction and target geometry are scale-normalized in the training loss.
Ray supervision uses the mean absolute difference of the six direction/origin channels, clips per-view loss at 100, and averages views with more than 100 valid pixels.
Camera supervision uses L1 translation and quaternion-encoding terms and a focal-encoding term with relative weights 1, 1, and 0.5.

\subsection{Training and validation data}
\label{sec:supp-data}

All four training stages use the same 22-source mixture (\cref{tab:data-mixture}).
Its prepared training inventory contains 198,154 scene/sequence entries and 68,188,516 frame entries.
Dataset-specific preparation uses the pipelines associated with MapAnything~\cite{keetha2026mapanything}, CUT3R, and R3~\cite{cut3r,r3}.
Converted records provide RGB images, intrinsics, camera-to-world poses, depth, world points, and validity masks.
The preparation workflow fixes source selections, checks decoded frames, builds read-only indexes, and records source orientation before training.

\begin{table*}[t]
\caption{\textbf{Prepared dataset sizes and training mixture.}
Counts refer to the selected prepared splits used by all four stages.
Sequence and frame-entry counts precede repetition; repeated draws do not multiply the frame column.
Nominal draws and shares use full-precision repeat factors before distributed partitioning and batch packing.
Validation gives the fixed pool and per-pass scene cap; a dash denotes no training-time validation from that source.}
\label{tab:data-mixture}
\centering\small
\setlength{\tabcolsep}{4pt}
\begin{tabular*}{\textwidth}{@{\extracolsep{\fill}}lrrrrrrr@{}}
\toprule
& \multicolumn{2}{c}{Prepared training inventory} & \multicolumn{3}{c}{Training sampler} & \multicolumn{2}{c}{Validation}\\
\cmidrule(lr){2-3}\cmidrule(lr){4-6}\cmidrule(l){7-8}
Source & Sequences & Frame entries & Repeat & Draws/epoch & Share (\%) & Pool & Cap\\
\midrule
ARKitScenes~\cite{data_arkitscenes} & 3,345 & 957,701 & 2.11 & 7,046 & 2.2 & -- & --\\
ASE (public V1)~\cite{data_ase} & 94,596 & 54,894,440 & 0.366 & 34,594 & 10.8 & 4,978 & 128\\
BlendedMVS~\cite{data_blendedmvs} & 450 & 104,618 & 21.4 & 9,610 & 3.0 & 43 & 43\\
CO3Dv2~\cite{data_co3d} & 2,511 & 251,745 & 3.83 & 9,609 & 3.0 & -- & --\\
DL3DV~\cite{data_dl3dv} & 9,967 & 3,405,892 & 1.77 & 17,616 & 5.5 & 129 & 128\\
Dynamic Replica~\cite{data_dynamicreplica} & 497 & 322,200 & 25.8 & 12,811 & 4.0 & 26 & 26\\
Hypersim~\cite{data_hypersim} & 492 & 47,734 & 3.91 & 1,921 & 0.6 & -- & --\\
MapFree~\cite{data_mapfree} & 920 & 522,883 & 12.2 & 11,211 & 3.5 & -- & --\\
Mapillary Planet Scale Depth~\cite{data_mpsd} & 67,857 & 801,577 & 0.142 & 9,610 & 3.0 & 3,569 & 128\\
MegaDepth~\cite{data_megadepth} & 266 & 40,831 & 36.1 & 9,610 & 3.0 & 3 & 3\\
MVS-Synth~\cite{data_mvs_synth} & 114 & 11,400 & 84.3 & 9,610 & 3.0 & 6 & 6\\
OmniWorld-Game~\cite{data_omniworld} & 11,424 & 1,876,660 & 1.54 & 17,616 & 5.5 & -- & --\\
Parallel Domain 4D~\cite{data_paralleldomain} & 813 & 768,983 & 31.9 & 25,945 & 8.1 & 44 & 44\\
SAIL-VOS 3D~\cite{data_sailvos} & 163 & 74,323 & 118 & 19,217 & 6.0 & 8 & 8\\
ScanNet~\cite{data_scannet} & 1,433 & 2,290,115 & 20.6 & 29,468 & 9.2 & -- & --\\
ScanNet++ v2~\cite{yeshwanth2023scannetpp} & 895 & 947,032 & 29.0 & 25,945 & 8.1 & 30 & 30\\
Spring~\cite{data_spring} & 34 & 9,508 & 28.3 & 960 & 0.3 & 3 & 3\\
TartanAir V1~\cite{wang2020tartanair} & 369 & 306,637 & 37.3 & 13,773 & 4.3 & -- & --\\
TartanAirV2-WB~\cite{wang2020tartanair} & 46 & 331,437 & 627 & 28,827 & 9.0 & 3 & 3\\
UnrealStereo4K~\cite{data_unrealstereo} & 8 & 14,400 & 480 & 3,843 & 1.2 & 1 & 1\\
Virtual KITTI 2~\cite{data_vkitti} & 60 & 19,000 & 36.0 & 2,162 & 0.7 & -- & --\\
WildRGB-D~\cite{data_wildrgbd} & 1,894 & 189,400 & 9.81 & 18,578 & 5.8 & -- & --\\
\midrule
\textbf{Total (22 sources)} & \textbf{198,154} & \textbf{68,188,516} & -- & \textbf{319,582} & \textbf{100.0} & \textbf{8,843} & \textbf{551}\\
\bottomrule
\end{tabular*}

\end{table*}

\paragraph{Inventory and mixture weights.}
A sequence is one entry addressed by the training reader.
MapFree counts dense sub-sequences, OmniWorld counts temporal segments, Hypersim counts camera trajectories, and Virtual KITTI 2 counts scene/condition/camera trajectories after excluding its held-out scene.
Frame entries are summed over these prepared training sequences, counting a frame again if another sequence references it.
Validation frames are excluded from the training inventory.

Training uses infinite shuffled sampling of repeated source indexes.
For a source with $n_i$ sequences and repeat factor $r_i$, the nominal draws per sampler epoch and its sequence-draw share are
\begin{equation}
\begin{aligned}
d_i &= n_i\lfloor r_i\rfloor + \lfloor n_i(r_i-\lfloor r_i\rfloor)\rfloor,\\
p_i &= d_i / \textstyle\sum_j d_j.
\end{aligned}
\label{eq:mixture-share}
\end{equation}
The mixture contains 319,582 nominal draws per sampler epoch.
The table reports shares to one decimal place and repeat factors to three significant digits.
These shares describe sequence draws before distributed partitioning and batch packing; image, token, and optimizer-step proportions also depend on the sampled view counts and batch sizes.
Fractional subsets are redrawn in each epoch.

\paragraph{Training inputs and validation.}
Each collection contains 2--18 views.
Inputs use nominal long side 504, patch size 14, and short/long aspect ratios from 0.33 to 1.0.
Batch orientation matches the source sequence's orientation, and resizing/cropping transforms RGB, geometry, and calibration together.
The 13 validation pools in \cref{tab:data-mixture} contain 8,843 scenes in total.
The deterministic cache uses seed 777, at most 128 scenes per source, and up to 24 frames per selected scene, yielding a cap of 551 scenes across the sources.
Validation runs every 2,000 updates: at R16 in Stage 1 and R16/24/32 in Stages 2--4.

\subsection{Quality evaluation and metric definitions}
\label{sec:supp-eval}

We use the dense MapAnything benchmark release, with 13 ETH3D, 30 ScanNet++, and 5 TartanAirV2-WB (Wide Baseline) test scenes.
For every scene and each $S\in\{2,4,8,16,24,32,50,100\}$, ten input collections are selected once and shared across models.
This gives 480 collections per view count and 3,840 per model.
Sampling uses data seed 777 and co-visibility thresholds 0.025 for ETH3D and 0.25 for the other two datasets.
A fixed manifest records frame identities and ordering before model-specific resizing; model inference uses seed zero.
ETH3D is not part of our training mixture. For ScanNet++ and TartanAirV2-WB, benchmark scenes are disjoint from the training and validation scene lists.

\paragraph{Image preparation and validity.}
Quality inputs retain each model's configured native width.
For ETH3D and ScanNet++, width$\times$height is $504\times322$ for \method{}, DVLT, and DA3; $512\times336$ for VGGT-Omega; and $518\times336$ for VGGT, Pi3, Pi3X, and MapAnything.
TartanAirV2-WB inputs are square at these respective widths.
Images, depth, and intrinsics undergo the same crop/resize transformation, followed by each model's declared RGB normalization.
ScanNet++ uses rendered depth.
TartanAirV2-WB additionally removes depth above the per-frame 95th percentile and applies the provided MoGe2 non-ambiguous mask.
Evaluation uses ground-truth valid depth and finite point masks, retaining valid nonzero target norms for relative metrics.

\paragraph{Geometry and normalization.}
For \method{} and DVLT, pointmaps are constructed directly from predicted rays and depth; camera poses and intrinsics are fitted from predicted rays.
The fitted poses define the camera frame used for the reported Z-depth.
Prediction and ground truth are each expressed in their own first-camera coordinate frame.
Their geometry is independently divided by the mean distance of valid points from that frame's origin, pooling valid pixels across the input collection (\texttt{avg\_dis}).
The same ground-truth validity mask defines both normalization factors.
Point coordinates, Z-depth, and camera translations share the corresponding factor.
Pose ATE is consequently expressed in scene-normalized coordinates.

\paragraph{Point and depth metrics.}
For a valid pixel, let $\mathbf p,\hat{\mathbf p}$ denote normalized target and predicted points and $z,\hat z$ their camera-frame Z-depths.
Point AbsRel averages $\|\hat{\mathbf p}-\mathbf p\|_2/\|\mathbf p\|_2$; depth AbsRel averages $|\hat z-z|/|z|$.
Point inliers@1.03 test $\max(\|\hat{\mathbf p}\|_2/\|\mathbf p\|_2,\|\mathbf p\|_2/\|\hat{\mathbf p}\|_2)<1.03$.
Depth inliers use the analogous ratio of scalar magnitudes.
These inlier rates compare magnitudes, while point AbsRel uses the full \mbox{vector residual}.
\looseness=-1

\paragraph{Pose metrics.}
Pose ATE averages Euclidean camera-center residuals after Horn rigid alignment of the predicted trajectory to the target trajectory:
\begin{equation}
\operatorname{ATE}=\frac{1}{S}\sum_{i=1}^{S}
\|\mathbf Q\hat{\mathbf t}_i+\mathbf b-\mathbf t_i\|_2,
\label{eq:ate}
\end{equation}
where $(\mathbf Q,\mathbf b)$ is the fitted rigid transform.
Pose AUC@5 uses all unordered camera pairs.
For each pair, its error is the larger of relative rotation angle and translation-direction angle (the latter treating opposite directions as equivalent).
The implementation bins these errors in one-degree intervals from 0 to 5 degrees, forms the cumulative pair fractions, and averages the five cumulative values, multiplied by 100.
The final histogram bin includes an error exactly equal to \mbox{5 degrees}.
\looseness=-1

\paragraph{Aggregation.}
Dense metrics are averaged over valid pixels per view, then over views in each collection.
Pose metrics are computed per collection.
Each dataset result averages its collections; with ten collections per scene this is also an equal scene average.
The reported cross-dataset curves average the three dataset means equally at each view count.
Aggregate results then average the eight view counts equally.
Inlier fractions are multiplied by 100 for display; Pose AUC is already in percent.
Mean task score is the arithmetic mean of the point-inlier, Pose-AUC, and depth-inlier percentages.

\subsection{Computational and resource measurements}
\label{sec:supp-resources}

Synthetic profiling uses square RGB inputs at each model's native width, H100 80GB, BF16 autocast, and batch size one.
\method{} and DVLT use $504\times504$ profiling inputs and convolutional depth readout.
They use decoder chunk size eight for both quality and resource evaluation; MapAnything uses memory-efficient inference with minibatch size one.
Decoder chunking partitions the readout while global attention operates on the full token collection.
Three warmup forwards precede five CUDA-synchronized timed forwards in evaluation mode without gradients.
Runtime includes the complete inference wrapper and geometry postprocessing.
We report the arithmetic mean and population standard deviation of the five times.
Peak allocated memory is the maximum of the five timed forward-pass peaks, including resident weights and inputs, divided by $1024^3$.
At each view count, we divide the mean runtime of DVLT ($R=16$) by that of each preset to obtain its speedup.

Architecture counts include matrix products, convolutions, and attention QK/AV operations, counting one MAC as two FLOPs.
They exclude pointwise operations and wrapper postprocessing.
Mean TFLOPs equally weights full-collection counts at the eight quality view counts, using the standardized square workload.
The preset-selection plot uses 1,000-view counts with aggregate 2--100-view quality.
Parameter totals count every unique parameter object in the instantiated model, including frozen and forward-unused modules; shared objects are counted once. The counts, in millions, are 1,228 for MapAnything, 1,360 for Pi3X, 959 for Pi3, 411 for DA3-Large, 1,356 for DA3-Giant, 1,257 for VGGT, 1,144 for VGGT-Omega, and 117 for DVLT at $R=8,16$ and all five \method{} presets.
\cref{tab:profiling,tab:resource-brackets} give measured 1,000-view costs and observed \mbox{resource-test brackets}.
\looseness=-1

\Needspace{8\baselineskip}
\section{\texorpdfstring{\raggedright Component Ablations and\\Qualitative Studies}{Component Ablations and Qualitative Studies}}
\label{sec:supp-ablations}
\label{sec:supp-pending}
\begin{figure*}[!t]
\centering
\papergraphic[width=0.96\textwidth]{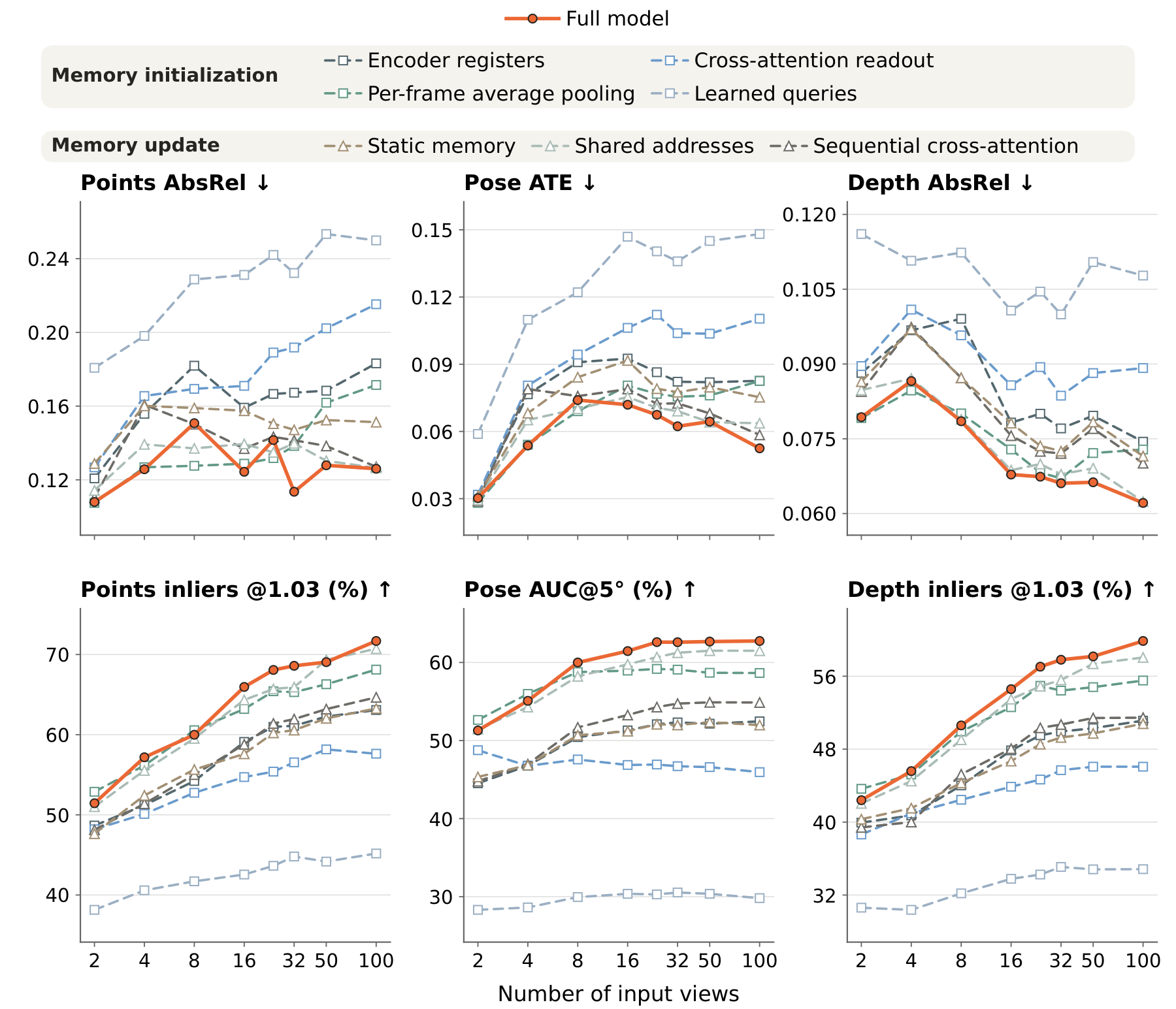}
\caption{\textbf{Memory initialization and update across input sizes.}
The full model is the common control for both groups. The Learned queries variant is shown by blue-gray open squares in the initialization group.}
\label{fig:supp-ablation-curves}
\end{figure*}

\subsection{\texorpdfstring{Ablation protocol}{Ablation protocol}}
\label{sec:supp-ablation-protocol}

\paragraph{Initialization and training budget.}
The eight memory branches and the Full Attention reference start independently from the same full-attention parent with Linear depth and decoder heads.
The parent is trained from DINO initialization for 200,000 optimizer updates on eight GPUs, with peak learning rate $3\times10^{-4}$ and no warmup.
It follows the Stage~1 recipe in \cref{tab:training-stages}, using full global attention and the eight-GPU large-batch setting: per-GPU packing caps of 288 images and 135,360 patch tokens.
This provides a common pretrained starting point for adapting the memory designs.

Each branch, including Full model, then receives 50,000 full-model updates on a single node with eight GPUs.
We use a smaller packing budget of at most 36 images and 20,736 patch tokens per GPU to make the comparison practical.
These are packing limits; the number of images per update varies with the sampled collections and resolutions.
Branches load only the parent's model weights at initialization.
Linear depth and decoder heads are retained, all modules are trainable, and decoding uses the final recurrent output.
Full Attention continues with full global attention throughout these additional 50,000 updates.

\paragraph{Variant definitions.}
Full model uses sampled image features to initialize memory.
Per-frame average pooling replaces this with spatially pooled patch features.
The Encoder registers variant adds a learnable $128\times768$ token bank; the selected tokens pass through the DINO encoder with each image, and their resulting features initialize memory.
Cross-attention readout adds a learnable $128\times768$ query bank, a separate cross-attention initializer, and normalization layers; the queries read patch features once to construct initial memory.
The Learned queries variant uses a learnable $128\times768$ query bank and adds each view's camera feature after the first local block to its selected queries, replacing the initializer used by Cross-attention readout.
All three learned banks are initialized from a zero-mean normal distribution with standard deviation $10^{-6}$, and the first $C$ entries are used at sampled capacity $C$.
The other new Cross-attention readout layers use their module constructors' initialization.
All newly introduced parameters are trained jointly with the shared weights.

Static memory does not pass the updated memory state to the next recurrent step.
The Shared addresses variant uses shared memory addressing for Gather and Broadcast.
Sequential cross-attention performs sequential writing and reading: it updates memory before reading from that updated state.
Full model, Per-frame average pooling, Static memory, Shared addresses, and Sequential cross-attention introduce no learnable initialization module.

\paragraph{Optimization and recurrent budgets.}
Training uses BF16, seed 42, and AdamW with $\beta_1=0.9$, $\beta_2=0.999$, $\epsilon=10^{-8}$, and weight decay 0.05 with the existing decay/no-decay parameter groups.
The peak learning rate is $10^{-5}$; the DINO encoder and patch embedding use a multiplier of 0.1, giving a peak of $10^{-6}$.
After 2,000 warmup steps, cosine decay reduces the learning rate to 1\% of its peak.
Automatic learning-rate scaling is disabled.
Gradient accumulation is one, the maximum gradient norm is 1.0, and gradient checkpointing is disabled.

For the memory variants, memory capacity $C$ is sampled from $\{16,32,64,128\}$ using indexed Beta$(2,1)$ sampling.
Recurrent depth $R$ is sampled over the integers 8--16 by scaling and rounding a continuous Beta$(2,1)$ variate.
We use interval conditioning with a linspace partition within each rollout.
Thus both budgets vary during training; validation and benchmark evaluation fix $C=64$ and $R=16$. Full Attention uses the same recurrent depths without a memory-capacity parameter.

\paragraph{Data and losses.}
All branches use the 22 data sources listed in \cref{tab:data-mixture}, with identical source order, repeat factors, sampling settings, and cache configuration across branches.
Collections contain 2--18 views, with nominal image size 504 and patch size 14; aspect ratio and packing budgets determine the actual image dimensions.
Training preserves the original orientation of each image.

Point, depth, ray, and camera losses each have weight one, with loss normalization enabled.
Point and depth losses disable confidence weighting; the point loss has no additional gradient term, while the depth loss uses an edge gradient term.
Ray and camera losses retain their default settings.
Independent benchmark evaluation constructs pointmaps from predicted rays and depth (\cref{sec:supp-eval}).

\paragraph{Validation and reported checkpoint.}
Training validation uses the 13 WAI validation sources at $R=16$, with $C=64$ and memory initialization seed zero for the memory variants.
All reported results use each branch's checkpoint at update 50,000.

The independent benchmark uses model seed zero and data seed 777.
We evaluate ETH3D, ScanNet++, and TartanAirV2-WB at 2, 4, 8, 16, 24, 32, 50, and 100 input views using the metric definitions in \cref{sec:supp-eval}.
The curves in \cref{fig:supp-ablation-curves} average the three datasets equally at each view count, and \cref{tab:ablation-results} additionally averages the eight view counts equally.
The reported comparison uses one training seed and one evaluation model seed.
The full model leads all six aggregate metrics among the eight memory variants; the curves show how the differences vary across input sizes.
The full-attention reference is discussed in \cref{sec:ablations}.

\subsection{\texorpdfstring{Qualitative studies}{Qualitative studies}}
\label{sec:supp-reasoning}

\begin{figure*}[!t]
\centering
\iflatexml
\includegraphics[width=\linewidth]{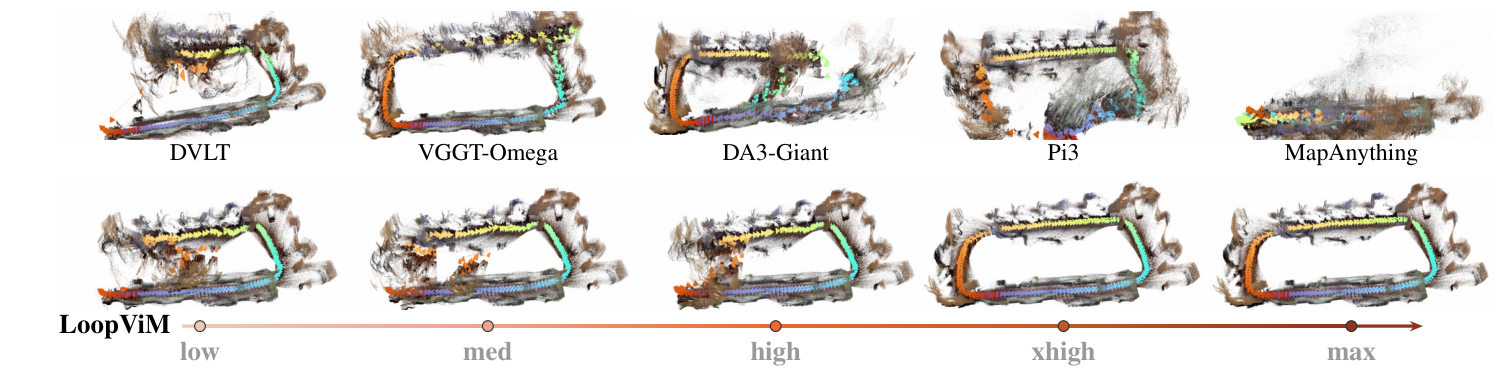}
\else
\setlength{\qualnamesep}{5pt}
\setlength{\qualtracksep}{5.5pt}
\setlength{\qualpresetsep}{4.5pt}
\qualpair{u02}{5}
\fi
\caption{\textbf{Geometric refinement with recurrent depth.} Five baselines (top) are compared with a low--max \method{} sweep (bottom). At fixed C64, increasing depth from high (R16) to xhigh (R24) separates the displaced return and yields a coherent \mbox{rectangular layout, which max retains.}}
\label{fig:qualitative-corridor}
\end{figure*}

\begin{figure*}[p]
\centering
\iflatexml
\includegraphics[width=\linewidth]{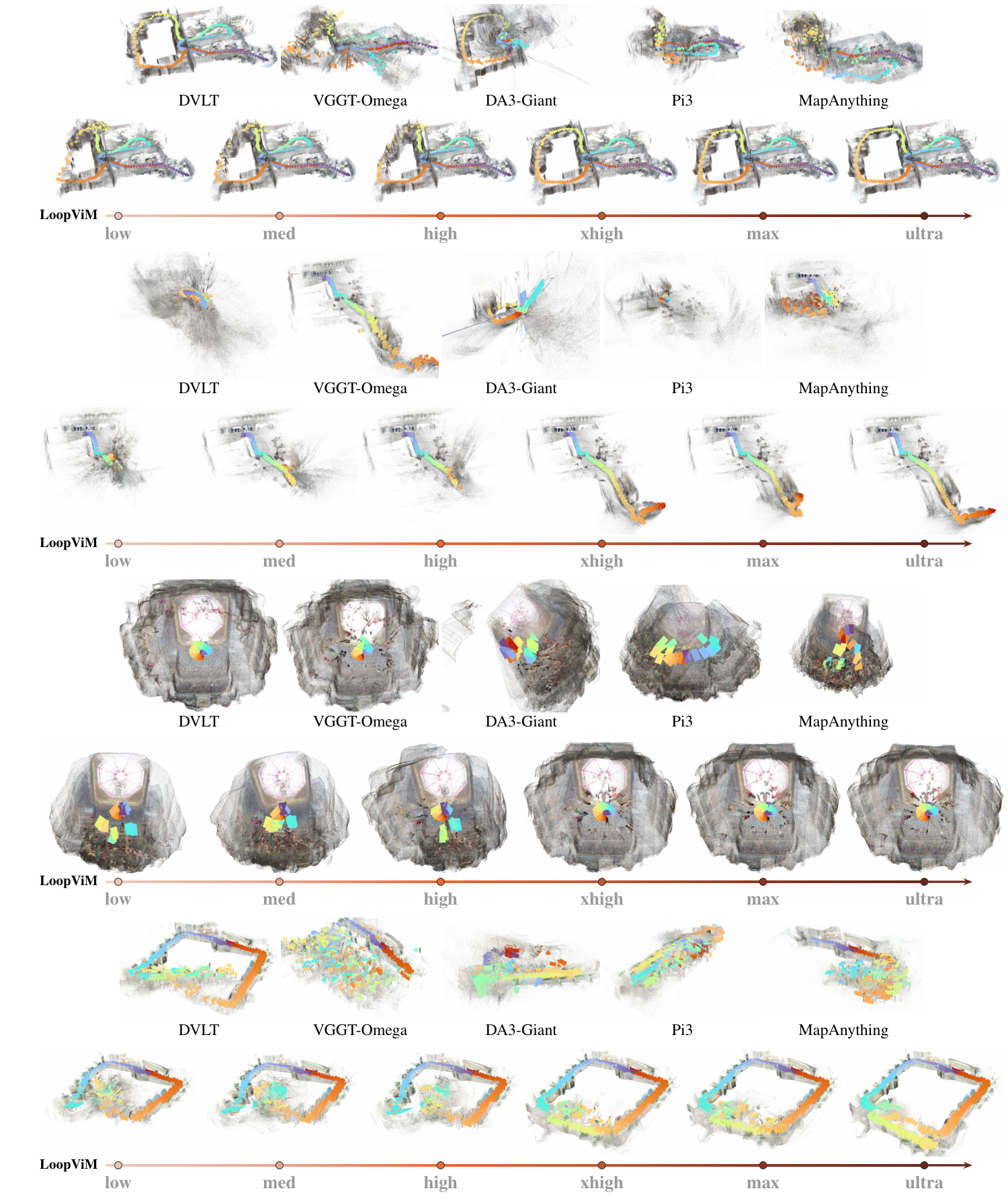}
\else
\offinterlineskip
\captionsetup{skip=3pt}
\setlength{\qualtracksep}{4.5pt}
\setlength{\qualpresetsep}{4.5pt}
\setlength{\qualnamesep}{5pt}
\qualpair{u04}{6}
\qualseparator[2pt]
\qualpair{u08}{6}
\qualseparator[2pt]
\qualpair{u09}{6}
\qualseparator[2pt]
\qualpair{u07}{6}
\par\vspace{2pt}
\fi
\caption{\looseness=-1\relax\textbf{Higher-effort refinement.} Larger budgets separate returning trajectories and recover more coherent layouts. Each scene pairs five baselines (top) with six effort settings (bottom). The first scene shows renewed overlap at ultra; the third scene stabilizes from xhigh onward.}
\label{fig:supp-higher-a}
\end{figure*}

\begin{figure*}[p]
\centering
\iflatexml
\includegraphics[width=\linewidth]{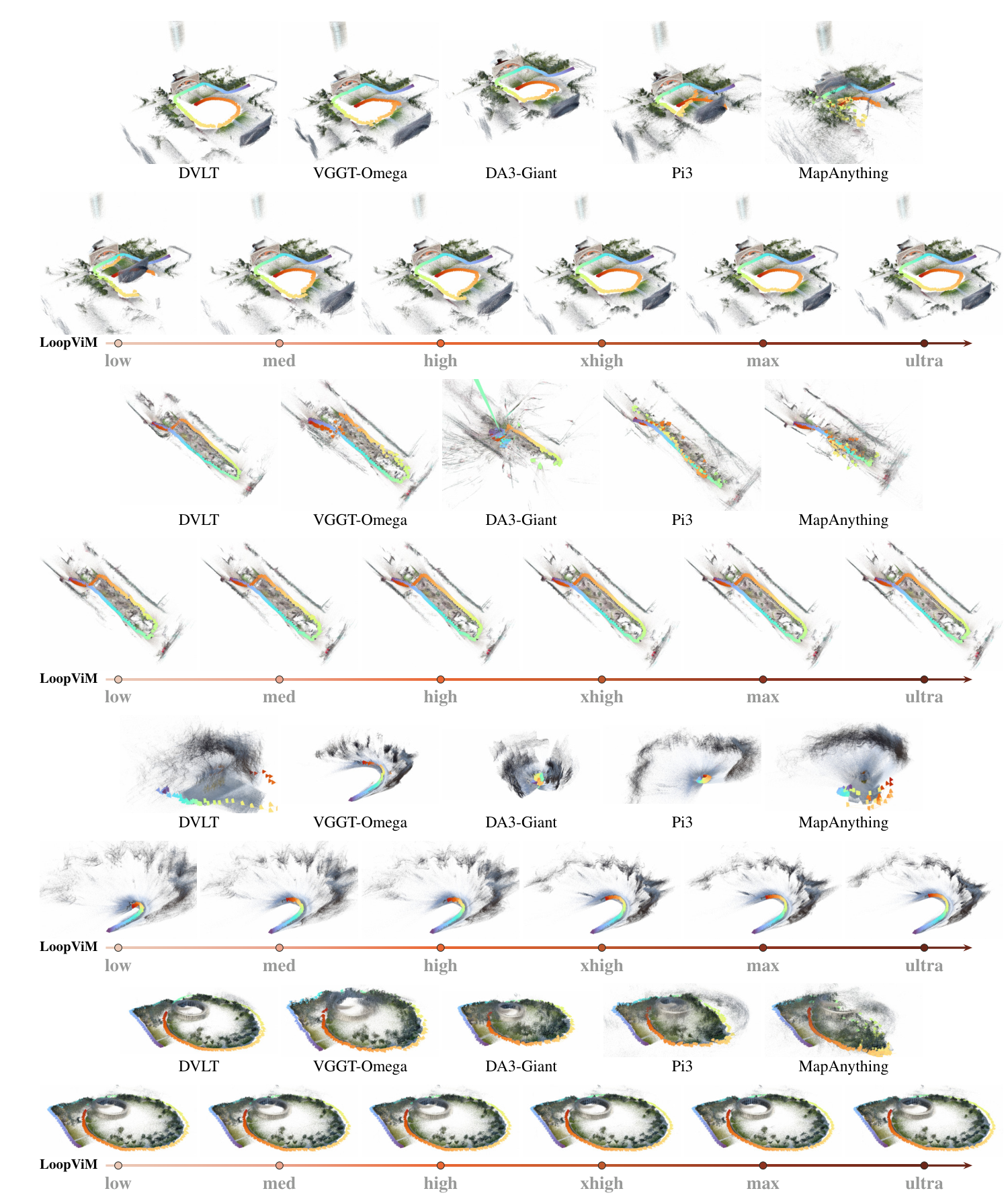}
\else
\offinterlineskip
\captionsetup{skip=3pt}
\setlength{\qualtracksep}{4.5pt}
\setlength{\qualpresetsep}{4.5pt}
\setlength{\qualnamesep}{5pt}
\qualpair{u10}{6}
\qualseparator[2pt]
\qualpair{u12}{6}
\qualseparator[2pt]
\qualpair{u13}{6}
\qualseparator[2pt]
\qualpair{u11}{6}
\par\vspace{2pt}
\fi
\caption{\textbf{Earlier stabilization.} The first scene recovers its main loop at med; the other scenes already show their overall paths at low effort. Subsequent settings give smaller layout changes. Each scene pairs five baselines (top) with the effort sweep (bottom).}
\label{fig:supp-early-a}
\end{figure*}

\paragraph{Videos and presets.}
All qualitative comparisons use the same paired layout. The top row shows DVLT R16, VGGT-Omega, DA3-Giant, Pi3, and MapAnything. The bottom row shows \method{} at low=C16/R16, med=C32/R16, high=C64/R16, xhigh=C64/R24, max=C128/R24, and, for eight additional scenes, ultra=C128/R32. The teaser, main-text scene, and supplementary corridor example (\cref{fig:qualitative-corridor}) stop at max. The four scenes in \cref{fig:supp-higher-a} show more pronounced changes at higher effort; the four scenes in \cref{fig:supp-early-a} stabilize earlier. The six-setting sweeps retain non-monotonic changes at the largest budgets.

\paragraph{Scene-dependent reasoning effort.}
The paired comparisons also show scene-dependent returns to effort. Some scenes require deeper refinement to separate returning trajectories, whereas others stabilize at a lower preset. The eight additional scenes group these behaviors and include ultra=C128/R32, exposing both further gains and reversals beyond max (\cref{fig:supp-higher-a,fig:supp-early-a}).

\paragraph{Rendering and display alignment.}
Effort and baseline inputs use the same sampling FPS within each scene. Reconstructions are placed in the selected reference frame using a global similarity alignment and rendered with a viewing camera, overlay settings, and reference-derived crop shared across effort and baseline comparisons. We remove the lowest-confidence 10\% of points and sky regions, sample at most 1.5 million points, and retain original RGB colors. Renderings retain the complete capture trajectories. The crop protects the reference capture paths; outlying baseline geometry can extend beyond it.

For display, we additionally scale and translate DVLT in the second scene of \cref{fig:supp-higher-a}, and DVLT and MapAnything in the third scene of \cref{fig:supp-early-a}. Each transform applies to points and capture poses together; these panels do not share an identical metric scale. Drift, folds, and dynamic-object ghosts are retained.

\section{\texorpdfstring{Additional Related Work}{Additional Related Work}}
\label{sec:supp-related}

\paragraph{Geometric evidence in visual representations.}
Analyses of cross-view completion and reconstruction models reveal correspondence structure, geometric priors and motion cues in intermediate features or attention~\cite{completioncorrespondence,geometricpriors,easi3r}; difficult view pairs can require later decoder updates~\cite{understandingmv}.
These findings motivate studying how recurrent computation integrates scene evidence and how much refinement is useful.

\paragraph{Recurrent depth and latent reasoning.}
Language-model studies distinguish stored knowledge~\cite{robertsknowledge,knowledgecapacity} from computation through text, sampling, extra positions or continuous states~\cite{cot,selfconsistency,snelltestcompute,pausetokens,coconut}.
Probes and interventions examine whether intermediate relations are available and causally used~\cite{patchscopes,latentmultihop,hoppingtoolate,depthefficient}.
Shared-depth transformers reuse learned transformations~\cite{universal,recurrentdepth,latentthoughts,ouro,relaxedrecursive,retrofittedrecurrence}, while iterative reasoners refine relational, hierarchical or solution states~\cite{relationalnetworks,hrm,trm,flowreasoning}.
Adaptive routing and budget-conditioned trajectories control depth~\cite{mixtureofrecursions,loopformer}.
Controlled multi-hop studies link recurrence to deeper composition but observe overthinking~\cite{loopthinkgeneralize}.
Theory, training studies and budget comparisons delimit computational capabilities and practical gains~\cite{loopprogrammable,loopedlearning,pathindependent,loopies,smelt,recurrenceworth,parcae}.
\method{} brings this question to spatial evidence integration with selectable refinement depth and working-memory capacity.

\paragraph{Reusing visual computation.}
Visual recurrence connects depth with iterative estimation~\cite{iterativeestimation,uncannyrecurrence}, extending to visual reasoning~\cite{loopvit}, representation distillation~\cite{raptor} and reconstruction~\cite{dvlt}.
Parameter sharing still leaves the cost of each attention step: language-model loops use linear or sparse attention~\cite{lt2}, while geometry transformers use token merging and cached merge decisions~\cite{fastvggt,litevggt}, asymmetric query/context compression~\cite{spark3r}, sparse attention~\cite{blocksparsevggt} or register-based communication~\cite{vggtomega}.
\method{} combines shared refinement with a compact global interface whose memory evolves alongside dense visual features.

\paragraph{Latent interfaces and intermediary attention.}
Differentiable memories support learned read/write operations~\cite{ntm,dnc} and multiple attention hops~\cite{memorynet}. Recurrent Memory Transformer passes memory tokens between sequence segments~\cite{rmt}, while Token Turing Machines read and write token memory as new observations arrive~\cite{tokenturing}.
Inducing tokens and latent arrays mediate input interaction and structured readout~\cite{settransformer,perceiver,perceiverio}; RIN and Agent Attention connect latent computation with dense-token updates~\cite{rin,agentattention}, while registers provide extra computation tokens~\cite{registers}.
State can persist across input blocks~\cite{blockrecurrent}, remain accessible across depth~\cite{cotformer,dreamer}, or evolve as working tokens~\cite{utmemory}.
Learned parameter banks remain fixed at inference~\cite{adaptiveloopsmemory}, whereas MELT shares caches across loops with sequence-dependent storage~\cite{melt}.
Within a fixed input collection, \method{} jointly refines dense visual and memory activations: memory conditions Gather/Broadcast addresses, and current Gather outputs supply broadcast values.

\paragraph{Spatial memory and streaming context.}
Memory has also been used to preserve scene evidence across sequential observations.
Spann3R retains prior scene information in an external spatial memory~\cite{wang2025spann3r}; CUT3R updates a persistent state as observations arrive~\cite{cut3r}; and Point3R associates memory pointers with 3D scene positions~\cite{point3r}.
WinT3R combines sliding-window reconstruction with a global camera-token pool~\cite{wint3r}, while LONG3R maintains memory for long-sequence streaming reconstruction~\cite{long3r}.
Other streaming systems cache prior features and manage bounded context through refresh, selection, fusion, compression, or eviction~\cite{stream3r,streamvggt,longstream,infinitevggt,ovggt,streamcachevggt,evict3r,gct}.

\paragraph{Fast weights and test-time learning.}
Linear-attention, fast-weight, and test-time-learning models encode context in adaptive associations or predictors~\cite{linearattention,fastweightprogrammers,tttlayers}.
Related reconstruction systems include VGG-T$^3$~\cite{vggttt}, ZipMap~\cite{zipmap}, LoGeR~\cite{loger}, and Scal3R~\cite{scal3r}.
TTT3R interprets recurrent reconstruction as online learning and uses alignment confidence to set the learning rate of memory updates~\cite{ttt3r}.

\paragraph{Iterative geometric estimation.}
Classical SfM, bundle adjustment and registration repeatedly reconcile geometric estimates~\cite{colmap,bundleadjustment,icp}.
Learned methods refine correspondence or depth recurrently~\cite{raft,itermvs}, alternate motion and depth estimation~\cite{deepv2d}, or combine predictions with geometric optimization or map registration~\cite{vggsfm,droidslam,mast3rslam,slam3r}.\vadjust{\penalty-10000}\linebreak
Iterative reconstruction also operates on Gaussian parameters, compact scene embeddings or latent tokens~\cite{resplat,ilrm,bat}.
These approaches differ in the state they update and the feedback they receive.
\method{} jointly refines dense visual features and persistent working memory through shared transformer steps, decoding geometry after the rollout.

\paragraph{Role and lifetime of state.}
These approaches differ in both the role and lifetime of their state.
Streaming methods accumulate scene evidence across incoming observations; adaptive-state methods encode context in associations or predictors; and geometric estimation updates explicit geometric variables.
\method{} maintains a compact communication state while repeatedly refining a fixed collection of dense visual features.
Memory and dense visual features evolve jointly within a forward pass, with memory reset between forward passes.

\section{\texorpdfstring{Further Discussion}{Further Discussion}}
\label{sec:supp-discussion}

\paragraph{Capacity, depth, and reasoning effort.}
Capacity and depth offer different ways to allocate computation: increasing $C$ enlarges the interaction interface, while increasing $R$ applies the shared updater more times.
Adapting both controls to scene content is a direction for future work.
The capacity--depth sweep demonstrates this budget choice at fixed model weights: all six aggregate metrics improve from $R=8$ to $R=24$, but improvements beyond $R=24$ are not uniform (\cref{fig:supp-capacity-depth}). The five presets summarize representative choices from the measured multi-metric tradeoff (\cref{sec:supp-operating-points}).

\paragraph{General interface, task-specific validation.}
The recurrent operator is expressed in terms of token sets, addresses, and shared updates.
This makes it a candidate for other domains with large observations and repeated inference.
Extending this interface to video depth estimation, point tracking, and multi-view novel-view synthesis is a direction for \mbox{future work}.

\end{document}